\pdfoutput=1
\documentclass[11pt]{article}
\PassOptionsToPackage{hyphens}{url}
\usepackage[preprint]{acl}
\usepackage[english]{babel}
\usepackage{float,adjustbox,placeins,xurl}
\usepackage{times,latexsym}

\usepackage[T1]{fontenc}
\usepackage{microtype}
\usepackage{graphicx}
\usepackage{booktabs}

\usepackage{amsmath,amssymb,amsfonts,amsthm}
\usepackage{xcolor}
\usepackage{tabularx}
\usepackage{multirow}

\theoremstyle{plain}
\newtheorem{theorem}{Theorem}
\newtheorem{proposition}[theorem]{Proposition}

\newtheorem{corollary}[theorem]{Corollary}
\theoremstyle{definition}
\newtheorem{definition}[theorem]{Definition}
\newtheorem{assumption}[theorem]{Assumption}

\theoremstyle{plain}

\newcommand{\E}{\mathbb{E}}
\newcommand{\PP}{\mathbb{P}}
\newcommand{\cC}{\mathcal{C}}
\newcommand{\cD}{\mathcal{D}}

\newcommand{\TV}{\mathrm{TV}}
\newcommand{\one}{\mathbf{1}}

\title{From Signs to Steps: Three Levels of Auditing Teacher-Guided Policy Updates}

\author{
\textbf{Sanjeda Akter}\thanks{Equal contribution.}\textsuperscript{,1}
\quad
\textbf{Ibne Farabi Shihab}\footnotemark[1]%
\thanks{This work is unrelated to his position at Amazon.}\textsuperscript{,1}
\quad
\textbf{Oishee Debnath}\textsuperscript{2}
\\[4pt]
{\normalfont\small \textsuperscript{1}BRAC University\quad \textsuperscript{2}North South University}\\
{\normalfont\small Corresponding author: Ibne Farabi Shihab
(\texttt{ibnfarabisihab@gmail.com})}
}
\hypersetup{pdftitle={From Signs to Steps: Three Levels of Auditing Teacher-Guided Policy Updates}}
\makeatletter
\ifacl@anonymize
  \hypersetup{pdfauthor={}}
\else
  \hypersetup{pdfauthor={Sanjeda Akter, Ibne Farabi Shihab, Oishee Debnath}}
\fi
\makeatother
\begin{document}
\maketitle

\begin{abstract}
A teacher can score one response correctly while assigning a wrong centered update direction elsewhere in its group. We audit the agreement of centered signs with verified answers, the loss added by the incoming gradient beyond a zero-gradient optimizer step, and the full step's effect relative to its starting checkpoint. On Level~3--5 MATH, a single response understates group error by 9.2 percentage points for Qwen and 6.6 for Llama, conditional on 57 and 53 eligible groups. Across three seeds on RACE and CommonsenseQA, stricter gating lowers Qwen's sign errors while raising native choice loss by 0.378 and 0.800 nats. Scaling logits on independent questions reduces both gaps to about 0.03 nats. On identical RACE training questions, the native loss contrast reverses in both families. Among 93 active proposals from twelve FP32 optimizer histories at the training rate, comparing the full step with the zero-gradient step and comparing it with the starting checkpoint give different harm verdicts 22 times. In a separate six-history audit, a screen reproduces its panel with 4.6\% fewer paired evaluations including validation. The panel census still disagrees with independent questions on 59 of 384 proposals.

\end{abstract}

\setlength{\abovedisplayskip}{4pt plus 1pt minus 2pt}
\setlength{\belowdisplayskip}{4pt plus 1pt minus 2pt}
\setlength{\abovedisplayshortskip}{2pt plus 1pt}
\setlength{\belowdisplayshortskip}{3pt plus 1pt}
\setlength{\parskip}{0pt}
\linespread{.985}\selectfont
\section{Introduction}\label{sec:intro}

Suppose a language model answers a question eight times. Four responses give answer A and four give B. A teacher prefers A, but the correct answer is C. Asked to judge a response containing B, the teacher gives the same reward as the answer key. What happens if we train on this group?

\begin{figure*}[t]\centering
\includegraphics[width=.74\textwidth]{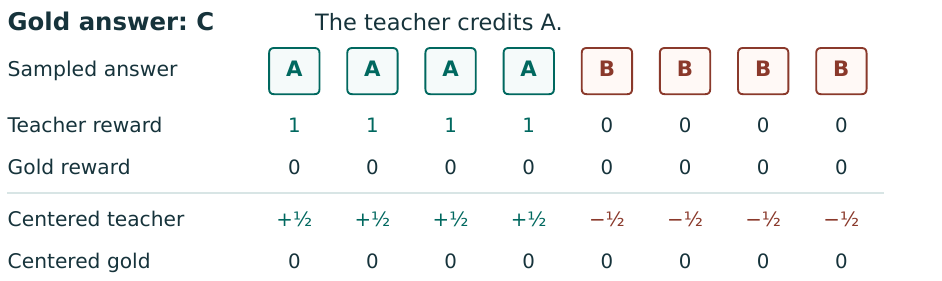}
\caption{A response probe agrees with the teacher on each B, even though all eight proposed centered signs differ from the verified zero. With four A and four B draws, individual reward error is $1/2$ and group error is one.}\label{fig:gate}
\end{figure*}

Group relative policy optimization (GRPO) subtracts the mean reward of the group from each individual reward~\citep{shao2024deepseekmath}. The teacher gives the four A responses a positive advantage and the four B responses a negative one. Under the answer key every advantage is zero (Figure~\ref{fig:gate}). A random check of the original rewards detects the problem only half the time. All eight proposed signs are wrong.

This distinction matters when a training procedure uses a teacher to choose between a reward update and another form of supervision~\citep{yang2026gopd,ko2026reopold,lu2026outcome}. A verified answer scores every completion of a question, so the same label budget can support either one response check or a check of every centered sign.

A verified group tells us whether to trust its signs. Before committing an update, we also need to know what its gradient contributes beyond the existing optimizer state and what the resulting parameters do on new questions. Table~\ref{tab:audit-targets} gives one observable comparison for each question. The comparisons use the same labeled answers, stored optimizer moments or evaluation questions on both sides of each pair.

We first quantify the gap between checking one response and checking the centered group (Proposition~\ref{prop:directions}) and bound the error on admissions (Theorem~\ref{thm:risk_audit}). We then follow what the gate changes: which questions receive updates, how much confidence the student places on its answers, and which loss differences survive temperature scaling (Sections~\ref{sec:experiments}--\ref{sec:training}). Finally, we compare a live gradient to a zero-gradient step and check the committed step on independent evaluation questions (Sections~\ref{sec:finite-confounds}--\ref{sec:material-history}).

On competition mathematics, checking one answer understated group error under the same step-by-step teacher for both student families. In choice training, holding admission volume fixed and holding question identity fixed give different answers about gated updates. We therefore retain the group, the training history and the loss panel as separate units of observation.

\begin{table}[t]\centering\small
\setlength{\tabcolsep}{2.4pt}
\begin{tabularx}{\columnwidth}{@{}lX@{}}\toprule
Audit target & Comparison\\\midrule
Centered signs & Teacher and verified advantages on every draw\\
Incoming gradient & Proposed and zero-gradient steps from the same optimizer state\\
Full step & Paired pre- and post-update loss on a held-out panel\\
\bottomrule
\end{tabularx}
\caption{Three decisions about a teacher-guided policy update.}\label{tab:audit-targets}
\end{table}

\section{Three Audit Targets}\label{sec:setup}

\subsection{Signs, Gradients, and Steps}

Let $G$ contain the responses to a prompt $X$ that enter the same centering operation. A frozen teacher supplies rewards $\hat r_i$, and an annotated answer determines verified rewards $R_i$. The proposed and verified advantages are
\[
 \hat A_i=\hat r_i-\overline{\hat r},\qquad
 A_i^\star=R_i-\bar R.
\]
Both means use $G$. The first target is the event $W_{\mathrm{sign}}$ that some nonzero $\hat A_i$ differs in sign from $A_i^\star$. A verified zero disagrees with either proposed nonzero sign. A rejected group contributes no update.

The second target, $d_H=L(\theta_H^{\rm proposal})-L(\theta_H^{\rm zero})$, compares $H$ steps from identical parameters and optimizer state, with or without the first incoming gradient. For the third target, let $L_A$ be the mean loss on held-out panel $A$. The full step from $\theta$ to $\theta'$ is materially harmful on $A$ when $H_A=\one\{L_A(\theta')-L_A(\theta)>h\}$. Sections~\ref{sec:finite-confounds} and~\ref{sec:material-history} define the two loss comparisons.

For the first target we audit error \emph{among admitted groups}. A rule that admits one question in a hundred can have one percent marginal error and fail on every admission. Appendix~\ref{app:conformal_margin} gives a marginal split-conformal baseline~\citep{vovk2005algorithmic,angelopoulos2023gentle}.

\subsection{The Error Missed by a Single Probe}\label{sec:three-directions}

First consider a group with two distinct answers $w$ and $b$. The teacher credits $w$, which accounts for a fraction $u\in(0,1)$ of the group. The correct answer $y$ may be absent. To see the effect of centering on the answer logits $z$, write $\pi_z=\operatorname{softmax}(z)$ and consider the ascent direction
\[
 g=\frac{1}{|G|}\sum_{i\in G}\hat A_i
                 \nabla_z\log\pi_z(a_i).
\]
This is the centered score-function term before clipping, normalization or an optimizer step.

\begin{proposition}[Two sampled answers]\label{prop:directions}
The teacher proposes $g=u(1-u)(e_w-e_b)$, where $e_j$ denotes the unit vector for answer $j$. The verified direction is $g$ if $y=w$, $-g$ if $y=b$, and zero otherwise. Let $R_G$ be the probability of a group error and $R_1$ the probability of a reward error on a uniformly drawn member of the same group. Then
\begin{equation}
 R_G-R_1=\E[(1-u)\one\{y\notin\{w,b\}\}].
 \label{eq:group-gap}
\end{equation}
The identity also holds conditional on admission by a fixed rule applied before the probe is drawn.
\end{proposition}

\begin{proof}
Each score gradient is $e_{a_i}-\pi_z$. The term in $\pi_z$ cancels because the advantages sum to zero. The responses in the two classes contribute $u(1-u)e_w$ and $-u(1-u)e_b$. Crediting $b$ interchanges the signs, and crediting neither class gives zero. If $y=b$, every response has the wrong binary reward. If $y$ is absent, only the fraction $u$ credited by the teacher has the wrong reward. Both cases give a group error. Taking expectations proves \eqref{eq:group-gap}.
\end{proof}

Let $f=(f_j)_j$ collect the empirical answer frequencies. With binary credit for a single answer class $j$, the logit direction is $g_j=f_j(e_j-f)$. Assume at least two answers occur and the teacher credits an observed answer $w$. Put $f_y=0$ if the correct answer is absent. For $r_j(a)=\one\{a=j\}$, the discrepancy on this group is
\begin{equation}
\begin{aligned}
 &\one\{g_w\ne g_y\}-\Pr_{a\sim f}\{r_w(a)\ne r_y(a)\}\\
 &\hspace{2em}=\one\{w\ne y\}(1-f_w-f_y).
\end{aligned}
\label{eq:all-class-discrepancy}
\end{equation}
When the teacher is wrong, a probe misses the error exactly when it draws an answer credited by neither scorer. Thus even a group containing the correct answer can have a large discrepancy (Appendix~\ref{app:all-classes}).

\subsection{Choosing a Gate from Labeled Questions}\label{sec:risk_audit}

We fix $M$ candidate gates $\lambda\in\Lambda$ on data independent of the audit sample. A gate admits a group when $A_\lambda(Z)=1$, where $Z$ contains a question, its sampled responses and the information needed to score them. Let $W_\lambda$ be the event that the gate admits the group and makes the error under study. For the response audit this event uses one independent uniform probe within the group. For the group audit it checks all centered signs. In both cases the question supplies one observation.

On $m$ independent audit units let $a_\lambda$ be the number of admissions and $w_\lambda$ the number with errors. Following work on risk control and selective prediction~\citep{angelopoulos2022ltt,angelopoulos2024crc,bates2021selective}, we test each candidate at level $\delta/M$. Its one-sided Clopper--Pearson upper bound is
\begin{equation}
 U(\lambda)=Q_{1-\delta/M}(w_\lambda+1,a_\lambda-w_\lambda),
 \label{eq:risk_ucb}
\end{equation}
where $Q_c(a,b)$ is the $c$-quantile of a beta distribution with parameters $a,b$. Set $U=1$ if $a_\lambda=0$ or $w_\lambda=a_\lambda$. Among gates with $U\le\beta$ we choose one with the largest number of admissions. We abstain if none qualifies. We use $\beta=.25$ for the centered-group audits.

\begin{theorem}[Risk among admitted groups]\label{thm:risk_audit}
Suppose the audit units are i.i.d.\ from $P_0$ and independent of candidate construction. With probability at least $1-\delta$ over the audit sample, every candidate with $U(\lambda)\le\beta$ and positive admission probability satisfies
\begin{equation}
 \PP_{P_0}(W_\lambda\mid A_\lambda=1)\le\beta.
 \label{eq:risk_guarantee}
\end{equation}
In particular, the selected gate inherits this bound for the error used to choose it.
\end{theorem}

Conditional on the admission count of a fixed gate, the error count is binomial. Exact inversion and a union bound over gates give the result (Appendix~\ref{app:proofs}). The argument permits all gates to share the same audit questions. Appendix~\ref{app:conformal_margin} also gives a marginal alternative that covers all centered advantages simultaneously on a new group.

\paragraph{After a policy update.}
Let $\rho>0$ and $\eta$ be the initial admission probability and conditional error rate, respectively. If the current group law is within total variation $\Delta$ of the original law, its conditional error among positive-probability admissions is at most
\begin{equation}
 \min\{1,\eta+\Delta/\rho\}.
 \label{eq:admission-shift}
\end{equation}
When the bound is below one, incorrect admission mass is at most $\rho\eta+\Delta$ and correct admission mass is at least $\rho(1-\eta)-\Delta$. The error fraction increases with the first mass and decreases with the second. Moving $\Delta$ from correct to incorrect admissions can attain the bound (Appendix~\ref{app:drift_theory}). A gate certified under the original policy can therefore lose its guarantee as the policy changes.

\section{What One Response Misses}\label{sec:experiments}

\subsection{Multiple-Choice Questions}

We draw eight answers per question from Qwen2.5-1.5B. A frozen Mistral-7B teacher scores the choices under two option orders. We use one question per RACE article and one per distinct CommonsenseQA stem~\citep{lai-etal-2017-race,talmor-etal-2019-commonsenseqa}. We compute each group's uniform-probe error by averaging over all choices of the probed member, giving a paired comparison with no extra sampling noise.

We first keep all occurrences of the two most frequent distinct answers. We then repeat the calculation with all eight draws, conditioning on at least two observed classes. Both comparisons come before any confidence-threshold selection. Table~\ref{tab:main-gaps} reports the results on the original questions, on fresh questions and on those same fresh questions with an equal mixture of the native and uniform distributions.

\begin{table}[t]\centering\small
\begin{adjustbox}{max width=\linewidth}
\begin{tabular}{@{}llrrr@{}}\toprule
& & Two & All & $\geq 3$\\
Task & Sampler & retained & draws & classes\\\midrule
RACE & Initial native & 7.8 & 8.3 & 14.9\\
CSQA & Initial native & 8.3 & 8.7 & 21.3\\
RACE & Fresh native & 7.5 & 8.6 & 18.7\\
CSQA & Fresh native & 10.2 & 10.8 & 16.9\\
RACE & Fresh exploratory & 6.1 & 7.7 & 8.8\\
CSQA & Fresh exploratory & 9.3 & 12.6 & 13.4\\\midrule
RACE & Llama native & 10.6 & 11.4 & 15.4\\
CSQA & Llama native & 10.3 & 11.9 & 18.0\\\bottomrule
\end{tabular}
\end{adjustbox}
\caption{Whole-group error minus expected single-response error in percentage points. The first estimate retains two answer classes. The last restricts the all-draw estimate to groups with at least three. The Llama student uses the same fresh questions and teacher. Appendix Tables~\ref{tab:category-decomposition}, \ref{tab:full-support} and~\ref{tab:llama-mc} give counts and intervals.}\label{tab:main-gaps}
\end{table}

In the two-class comparison a response check understates group error by 6.1--10.2 percentage points. With at least three distinct answers the difference ranges from 8.8 to 21.3 points. The initial panels contain only 37 and 34 groups in this last comparison, below the planned minimum of 40. The four fresh Qwen panels contain 82 to 1,023 such groups. Llama-3.2-3B-Instruct also shows a gap on the same 1,200 questions per task and the same Mistral teacher~\citep{meta2024llama32card}.

\paragraph{How many groups can we admit?}
Under native sampling, only 346 of 1,200 fresh RACE questions and 369 of 1,200 CommonsenseQA questions yield at least two distinct answers. Neither fitted rule passes the 25\% audit. Uniform exploration raises eligibility to 1,168 and 1,192. The audited predictors then admit 851 and 816 groups, with simultaneous upper risk bounds of 11.9\% and 23.3\% on the test sets (Appendix Table~\ref{tab:category-release}).

We also hold the ranking fixed, using the teacher's probability for its preferred answer. On CommonsenseQA the response audit admits 818 groups, of which 164 contain a centered error. The group audit admits 465, of which 50 contain an error. The 816 admissions above use a fitted predictor. Neither a richer ranking nor a gate based on parameter gradients improves admissions over direct thresholding on both tasks (Appendix~\ref{app:followup-design}).

\subsection{Free Responses to Mathematics Questions}

A question enters the free-response sign comparison if the teacher and all eight student answers parse and the teacher assigns both rewards within the group. This conditioning matters: on SVAMP and ASDiv only 41/180 and 23/180 groups were eligible~\citep{svampstudy,asdivstudy}. On 320 GSM8K questions~\citep{cobbe2021gsm8k}, a concise Qwen2.5-7B teacher solved 80 (25\%). The group-minus-probe gaps were 14.3 and 20.5 points for Qwen2.5-Math-1.5B and Llama-3.2-3B, on only 14 and 28 eligible groups. Changing the teacher prompt to step-by-step on these same questions raised its accuracy to 271/320 (85\%); the gaps fell to 4.2 and 1.4 points on 54 and 80 eligible groups. The prompt changed which groups qualified. Appendix Tables~\ref{tab:general-gsm-main} and~\ref{tab:gsm-prompt-control} report the counts, intervals and shared-eligibility comparison.

\paragraph{A prospective MATH replication.} We froze a step-by-step prompt, extractor, and question sample before generating answers on Level~3--5 MATH~\citep{hendrycks2021math}. Both students saw the same 320 draws (289 distinct questions) from a disjoint frame of numerical problems in six subjects. The general 7B teacher solved 182/320. Table~\ref{tab:math-centered-levels} pairs each group verdict with all eight possible single-response checks.

\begin{table*}[t]\centering\small
\begin{tabular}{@{}lrrrrrr@{}}\toprule
Student & Complete & Eligible & Wrong groups & Wrong probes & Gap (pp) & Joint 95\% interval\\\midrule
Qwen Math 1.5B & 203 & 57 & 15/57 & 78/456 & 9.21 & $[+1.45,+32.97]$\\
Llama 3.2 3B & 90 & 53 & 5/53 & 12/424 & 6.60 & $[+0.33,+19.57]$\\
\bottomrule\end{tabular}
\caption{Level 3--5 MATH. Complete counts draws whose teacher and eight student answers all parse. Eligibility additionally requires nonconstant teacher rewards. Each eligible group contributes eight probes. Intervals jointly cover the two conditional gaps.}\label{tab:math-centered-levels}
\end{table*}
In groups with at least three distinct answers, the observed gaps are 16.5 points for Qwen and 9.5 for Llama. With exactly two answers, they are 0.5 and 0.0 points (Appendix Table~\ref{tab:math-class-count}). These subgroups are descriptive.

\section{Why Cleaner Signs Do Not Guarantee Lower Loss}\label{sec:training}

A training gate governs which groups update the student, and so changes the samples that follow. We train rank-eight query and value LoRA adapters on Qwen2.5-1.5B-Instruct and Llama-3.2-3B-Instruct on RACE and CommonsenseQA~\citep{qwen2025qwen25,meta2024llama32card}. Appendix~\ref{app:fresh-training} also reports a 7B CommonsenseQA control. At each of 200 opportunities we draw eight answer letters from $.75\,\operatorname{softmax}(z/1.5)+.25/K$ on each of four new questions with $K$ choices. Mistral-7B credits its highest-scoring sampled answer. The two gates use the same 256 design and 768 audit questions. They select among four confidence cutoffs and an all-eligible rule using the same 25\% risk limit and a failure allowance of .005 per test.

Each arm sees the same questions and sampling random numbers in each of three independent training histories. The ungated teacher arm accepts every group with nonconstant teacher rewards. The gold arm uses verified rewards. Any rejected group consumes its opportunity, and each nonempty usable batch receives two clipped GRPO epochs. The two-family comparison scores the same 256 test questions at initialization and opportunity 200. The earlier Qwen natural trajectories also record every 25 opportunities (Appendix~\ref{app:training-protocol}).

\subsection{Choice Loss and Accuracy}

The main comparison uses deterministic FP32, full context for student and teacher, and a KL weight of .20 relative to the initial behavior policy. Appendix Table~\ref{tab:grpo} reports greedy accuracy and choice cross-entropy (CE) under the native and behavior distributions.

\begin{table*}[t]\centering\small
\begin{tabular}{@{}lllrrr@{}}\toprule
Student & Task & Admission design & Native CE & Scaled CE (paired 95\%) & Accuracy (pp)\\\midrule
Qwen & RACE & Natural gates & +0.378 & +0.030 $[-0.0002,+0.0611]$ & -1.69\\
Qwen & RACE & Identical questions & -0.635 & -0.019 $[-0.037,-0.003]$ & -0.26\\
Qwen & CSQA & Natural gates & +0.800 & +0.034 $[-0.003,+0.076]$ & -1.69\\
Qwen & CSQA & Identical questions & 0.000 & 0.000 $[0.000,0.000]$ & 0.00\\
Llama & RACE & Natural gates & +0.371 & +0.026 $[-0.012,+0.066]$ & -1.17\\
Llama & RACE & Identical questions & -0.788 & -0.017 $[-0.051,+0.017]$ & -1.43\\
Llama & CSQA & Natural gates & +1.162 & +0.070 $[+0.018,+0.122]$ & +0.39\\
Llama & CSQA & Identical questions & 0.000 & 0.000 $[0.000,0.000]$ & 0.00\\
\bottomrule\end{tabular}
\caption{Group minus response after 200 opportunities. Both families use three fitted seeds. Each checkpoint uses 256 design questions to fit its temperature and 256 disjoint test questions for evaluation. Intervals resample calibration and test questions independently, pairing seeds and policies within each split. The identical-question contrast restarts both arms under conditional action sampling.}\label{tab:p29-two-families}
\end{table*}

On Qwen, the group gate reduces the fraction of admitted groups with a wrong sign from 24.3\% to 13.6\% on RACE and from 20.5\% to 13.1\% on CommonsenseQA (Appendix Table~\ref{tab:stable-controls}). Native loss, however, increases by .378 nats on RACE and .800 on CommonsenseQA. The respective paired 95\% question intervals are $[.101,.664]$ and $[.411,1.216]$.

The group gate yields 13 fewer correct predictions out of 768 on each task ($-1.69$ points, with both paired intervals including zero). Does this loss difference survive a change in confidence scale? We fit a single temperature per checkpoint on three of four question folds, and score each question only when held out~\citep{pmlr-v70-guo17a}. Positive temperature scaling preserves the greedy prediction. The scaled group-minus-response differences are $.028$ nats ($[-.002,.056]$) on RACE and $.033$ ($[-.002,.071]$) on CommonsenseQA. Ten-bin top-label calibration error differs by $-.94$ and $+.16$ points after scaling, with both intervals spanning zero. Most of the native loss gap is sensitive to confidence scale. A scalar fit cannot identify which training questions caused it (Appendix~\ref{app:temperature}).

Fitting on independent design questions reproduces Qwen's attenuation (Table~\ref{tab:p29-two-families}). For Llama, scaled group-minus-response CE is $+0.026$ on RACE ($[-0.012,+0.066]$) and $+.070$ on CommonsenseQA ($[+.018,+.122]$). On CommonsenseQA the native difference is $+1.162$ nats, and the accuracy difference is $+.39$ points ($[-1.95,+2.73]$).

\subsection{Which Questions Are Lost?}

Of 2,400 Qwen groups offered across three seeds, the response and group gates admit 1,995 and 1,451 on RACE. The corresponding numbers are 1,441 and 975 on CommonsenseQA. A four-question batch can still supply a gradient if only one group passes. The number of optimizer steps falls by 2.0\% and 7.9\%, respectively. The RACE response gate admits every eligible group, so it is identical to the ungated arm.

\begin{figure}[t]\centering
\includegraphics[width=.84\columnwidth]{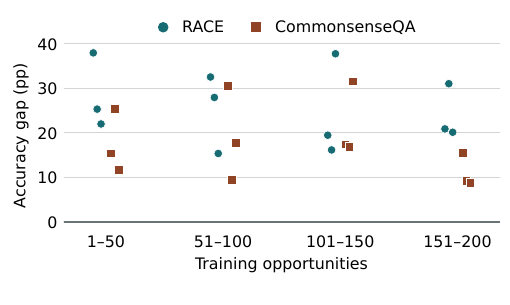}
\caption{Initial student accuracy on questions retained by both gates minus accuracy on questions admitted only by the response gate. Each point is one seed in one 50-opportunity window, using identical frozen-student draws for both decisions.}\label{fig:gate-selection}
\end{figure}

To measure selection before the policies diverge, we apply both rules to identical groups drawn from the frozen initial student. On RACE the student correctly answers 82.9\% of questions accepted by both gates and 57.5\% of those accepted only by the response gate. On CommonsenseQA these figures are 82.8\% and 65.5\%. The difference holds in every seed and every 50-opportunity window (Figure~\ref{fig:gate-selection}). The stricter gate changes both the number and the difficulty of the training questions.

\paragraph{Matching admission volume.} We thin response-gate admissions to match each group-gate count within successive 50-opportunity windows. Group minus thinned native CE is $+.402$ nats on RACE and $+.948$ on CommonsenseQA. After scaling, differences remain at $+.031$ ($[+.006,+.056]$) and $+.044$ ($[+.007,+.083]$). The group gate selects questions with higher initial accuracy and still takes more steps at equal admission volume (Appendix~\ref{app:volume-control}).

\paragraph{Holding questions and update times fixed.} For each seed, restart two adapters on the exact question IDs and batch positions chosen by the natural group gate. Each arm samples an eight-answer group from its own current policy conditional on passing its gate. The optimizer step counts match exactly. On RACE, group minus response now favors the group arm in native CE for both Qwen ($-.635$ nats) and Llama ($-.788$). After temperature scaling, the contrasts are $-.019$ ($[-.037,-.003]$) and $-.017$ ($[-.051,+.017]$), respectively. Neither accuracy interval excludes zero. On RACE the two gates permit different credited answers on all 1,451 Qwen and 1,450 Llama training instances. On CommonsenseQA both cutoffs exceed one half in each family, so only the teacher's top option can qualify. The two conditional samplers produce identical held-out logits on all three seeds (975 Qwen and 955 Llama training instances).

\paragraph{Varying difficulty at fixed training volume.} We train with gold rewards on the two easiest or two hardest questions in each RACE batch by initial gold loss. Every arm takes 400 steps. Harder questions lower native CE by 2.88 nats at $10^{-4}$ and 1.96 at $2.5\times10^{-5}$. The lower rate reduces loss in both banks and costs 2.34 accuracy points in the hard bank (Appendix Table~\ref{tab:difficulty-factorial-delta}). This shows difficulty alone can move native CE at fixed reward correctness and step count; it does not match the gated admissions' difficulty, so it does not establish that difficulty fully explains the loss gap under group gating.

\paragraph{Stability after training.} The eight-draw distribution on observed prompts shifts by up to .215 TV on RACE and .286 on CommonsenseQA. The resulting upper bounds on sign risk reach .588 and .906, although directly measured group risks average .136 and .131 (Appendix~\ref{app:drift_theory}). This limits what the initial gate certificate can say about later updates.

\section{What the Incoming Gradient Changes}\label{sec:finite-confounds}

Given the same checkpoint and optimizer state, compare an actual gradient step with one that supplies explicit zero gradients to the participating parameters. Both retain inherited momentum; inactive parameters remain inactive. Then $d_1=L_{\rm full}-L_{\rm zero}$ estimates the contribution of the incoming gradient on the chosen loss panel. The full-step change adds the inherited contribution $L_{\rm zero}-L_{\rm pre}$.

A controlled double-precision readout replay illustrates the distinction over multiple steps. On rank-32 RACE, none of 327 full steps increases held-out loss by more than $10^{-6}$ nats, yet 124 increase it relative to the matched zero-gradient clone. We also apply identical stored continuations for 10 and 25 steps, recomputing gradients at each branch's own parameters (Appendix Table~\ref{tab:optimizer-ablation}). The linked AdamW replay below measures the two one-step changes on the same naturally trained adapters.

\section{When the Full Step Raises Loss}\label{sec:material-history}

\subsection{The Decision on a Fixed Panel}\label{sec:method}

For a fixed screening panel $A$ of $N$ questions, let $L_i$ and $L'_i$ be the losses before and after the proposed step. We block at the census if
\begin{equation}
 \frac{1}{N}\sum_{i\in A}(L'_i-L_i)>h,\qquad h=.01\text{ nats}.
 \label{eq:harm}
\end{equation}
We ask how many evaluations it takes to reproduce this verdict on $A$, then check agreement with a disjoint validation panel $B$.

For bounded differences, a sequential betting test can examine the questions in random order and stop on either side of $h$~\citep{waudbysmith2024betting}. For native cross-entropy the conservative numerical range is too large for this test to stop early. A one-sided test can instead exploit that all post-update losses are nonnegative.

Let $b$ be the cached pre-update mean. Under the null of no material increase, the post-update losses sum to at most $N(b+h)$. After $t-1$ observations the next loss has conditional expectation at most
\[
 u_t=\frac{N(b+h)-\sum_{i<t} L'_i}{N-t+1}.
\]
For $u_t>0$ and a fixed $0<c<1$, the factor $1-c+cL'_t/u_t$ is nonnegative and has conditional expectation at most one. Thus a mixture of products of these factors can flag an increase without bounding the largest possible loss. If the observed sum already exceeds the total allowed under the null, the increase is certain. The test can stop early to block a step. It uses the exact verdict when it reaches the census. Appendix~\ref{app:betting} gives the stopping thresholds, boundary cases and proof.

\subsection{Testing the Decision on Other Questions}

At opportunity 100 we take ungated 1.5B checkpoints from three RACE and three CommonsenseQA histories under the original 384-token student protocol with a .02 behavior KL weight. We clone the adapters and AdamW state for 64 proposals per history, crossing eight disjoint four-question batches with four rates and two teacher conditions. These interventions generate 231 material harms on $B$ and at least seven per history (Appendix Table~\ref{tab:raw-screen-history}).

\begin{table}[t]\centering\small
\setlength{\tabcolsep}{3pt}
\begin{adjustbox}{max width=\columnwidth}
\begin{tabular}{@{}lrrrr@{}}\toprule
Screen on $A$ & Miss & Block & Eval. & Saved\\\midrule
First 48 & 56 & 34 & 92,160 & 37.5\%\\
Fixed 174 & 42 & 21 & 140,544 & 4.7\%\\
Full 192 & 33 & 26 & 147,456 & 0.0\%\\
Budget only & 33 & 26 & 142,721 & 3.2\%\\
One-sided test & 33 & 26 & 140,660 & 4.6\%\\
\bottomrule
\end{tabular}
\end{adjustbox}
\caption{Native-CE screening across 384 proposals. Miss and Block count harmful steps missed and safe steps blocked relative to full panel $B$. Evaluation counts include all of $B$. Savings use Full 192 as the reference.}\label{tab:raw-screen}
\end{table}

\paragraph{Arithmetic and inherited state.} Deterministic FP32 replays from three BF16-trained histories show 62 full-step versus 6 incoming-gradient harms on RACE seed 11, 19 versus 16 on RACE 47, and 10 versus 19 on CommonsenseQA 47 (64 proposals on $B$ per history). Compared with the BF16 replay, 21/64 and 10/64 full-step verdicts switch on RACE 47 and CommonsenseQA 47, and 30/64 incoming-gradient verdicts switch on RACE 11. These histories span high, intermediate and low archived full-step harm counts; they do not estimate prevalence across histories (Appendix Tables~\ref{tab:adamw-fp32} and~\ref{tab:adamw-fp32-replay}).

The two-sided native-CE test needs the whole panel at its conservative numerical bound. The one-sided replay stops early on 202 proposals, with 152 stops from exceeding the remaining loss budget and 50 from the betting threshold. It reproduces all 384 census decisions on $A$. Mean screening depth falls from 192 to 174.3 (9.2\% fewer evaluations on $A$). Including all of $B$ reduces the savings to 4.6\%. These counts use cached means on $A$, requiring 1,152 baseline question scores across six histories. The loss-budget rule alone saves 6.42\% of panel-$A$ scores. Betting adds 2.80 percentage points on the same proposals (Appendix~\ref{app:betting}).

Fixed 174 uses nearly the same budget as the one-sided screen and misses 42 harms on $B$. It also disagrees with the census of $A$ on 20 proposals. Across 1,000 resampled permutations of $A$, it misses 37.6 harms and blocks 25.7 safe steps on $B$ on average (Appendix~\ref{app:betting}).

A census removes sampling uncertainty within panel $A$. Agreement with a disjoint panel $B$ remains an empirical question. Even the full census of $A$ misses 33 harms on $B$ and blocks 26 safe steps. For CommonsenseQA seed 29 it finds only one of seven harms. First 48 misses 56 harms, while clipping loss differences changes 100 validation verdicts (Table~\ref{tab:raw-screen}, Appendix~\ref{app:betting}).

\paragraph{All three decisions from the same optimizer state.} We restart the naturally response-gated terminal adapters and AdamW moments from the same two families, two tasks and three seeds as the training comparison. Each history supplies eight fresh four-question proposals. Each proposal is evaluated at the training rate and a second, higher rate. Panels $A$ (192) and $B$ (384) contain disjoint sources. An inactive proposal takes no optimizer step.\par
For the prespecified example (Qwen, RACE, seed 11, proposal 4), 0/4 admitted groups contain a centered-sign error. On $B$ the full step changes CE by +0.02707 nats relative to its checkpoint and -0.00015 relative to its zero-gradient clone. On $A$ its full-step change is +0.02005 nats. The three binary flags on $B$ are 0, 0 and 1 at the registered thresholds.

At the training rate, the full and zero-clone comparisons disagree on 22 active proposals. On Qwen, 20 of these proposals exceed the loss threshold only against the starting checkpoint. On Llama, 2 exceed it only against the zero-gradient clone. The opposite pattern occurs zero times in each family at this rate. The screen reproduces the census of $A$ on all 96 proposals. On the higher-rate proposals it differs from that census once. The full census itself disagrees with $B$ on 3 and 2 proposals at the two rates.
\begin{table}[tbp]\centering\small
\setlength{\tabcolsep}{2.8pt}\begin{tabular}{@{}lrrrrrr@{}}\toprule
Rate & Active & Sign & Incoming & Full & Miss & Block\\\midrule
$10^{-4}$ & 93 & 47 & 9 & 27 & 3 & 0\\
$.002$ & 93 & 47 & 30 & 49 & 1 & 1\\
\bottomrule\end{tabular}
\caption{Linked FP32 replay, 96 proposals per rate. Sign counts active proposals with any wrong centered sign. Incoming and Full count CE increases above .01 nats on $B$ relative to the zero-gradient clone and pre-step checkpoint. Miss and Block compare the full census of $A$ with $B$.}\label{tab:p29-linked}
\end{table}

\section{Related Work}\label{sec:related}

\paragraph{Teacher-guided updates.} Hybrid methods combine reward updates with distillation~\citep{yang2026gopd,ko2026reopold,nvidia2026nemotron_cascade2,li2026srpo,yang2026rlsd,hubotter2026sdpo,wang2026distilled}. \citet{lu2026outcome} route groups to REINFORCE, teacher KL or abstention. A concurrent study audits positive credit on individual responses under fixed quotas. We instead center within the sampled group, which changes the unit of error, and add two further targets, the incoming gradient and the full optimizer step with its held-out-loss screen. The studies share the arithmetic completions and RACE articles identified in Limitations. The centered-group, clone and full-step experiments reported here use their own estimands and records.

\paragraph{Optimizer state and reward misspecification.} Momentum and AdamW carry information forward across gradients~\citep{sutskever2013importance,kingma2015adam,loshchilov2019decoupled}. Reward misspecification can make optimizing a proxy conflict with the underlying outcome~\citep{amodei2016concrete,manheim2018goodhart}. We compare a proposed gradient with a zero-gradient step from the same stored state.

\paragraph{Calibration and sequential testing.} Our conditional audit uses risk control and selective prediction~\citep{angelopoulos2024crc,angelopoulos2022ltt,bates2021selective}. The initial-law assumption connects to online calibration and shift~\citep{gibbs2021adaptive,park2020calibrated,barber2023conformal,tibshirani2019conformal}. Betting without replacement can test a fixed panel mean~\citep{waudbysmith2024betting}. We use loss nonnegativity to screen native CE and measure the separate problem of transfer to new questions.

\section{Conclusion}\label{sec:conclusion}

Log the question identifier, initial difficulty, all sampled rewards and centered signs, and which groups reached an optimizer step. Evaluate native and recalibrated choice probabilities on the same questions: a large native loss increase can coincide with much smaller differences after scaling. To assign harm to an incoming gradient, save the optimizer moments and step counter and score a zero-gradient clone. To decide whether to commit the full step, record the loss threshold and both panel identities. Even exact screening on one panel leaves sampling uncertainty on the other.

\FloatBarrier
\label{pg:p29-main-end}

\section*{Limitations}\label{sec:p29-limitations}

We audit binary credit for final answers. The multiple-choice training uses an answer-letter policy. GSM8K gaps condition on complete groups with varying teacher rewards. The concise prompt leaves 14 and 28 eligible groups, and the step-by-step prompt leaves 54 and 80. Comparisons depend on the teacher prompt and answer extraction. They leave the effect of the audit on intermediate reasoning open.

The conditional sign bound applies under the initial sampling law. Training uses answer-letter actions on two English multiple-choice tasks and three seeds per task. Temperature scaling measures changes in confidence on these choices; it does not recover calibration for open-ended generation. A positive scalar cannot change the answer ranking. The full-context protocol retains the original RACE eligibility filter and changes context length, arithmetic precision and KL weight together. Earlier arithmetic completions and 1,961 RACE articles are shared with a concurrent study; the articles enter the readout study (Appendix~\ref{app:readout-screen}). The new panels exclude the recorded source identifiers from that study.

The MATH test samples numerical-answer problems with parseable references. Only 57 Qwen and 53 Llama groups satisfy the joint parsing and admission conditions. These estimates leave open the risk on unparseable solutions, proofs and nonnumeric answers. The question-matched training control conditions on the group gate's realized admissions. It tests differences in accepted response groups for those questions. The accuracy and temperature intervals condition on three fitted seeds and describe variation across evaluation questions. An effect on this subset need not describe training on the questions both gates dropped.

The separate six-history screen crosses four learning rates and two teacher conditions. The resulting harm frequencies cannot estimate the incidence of harmful steps in routine training. Within each task the histories use common screening and validation questions. Its 384 proposals come from six optimizer histories. The twelve-history FP32 comparison also reuses panels within a task and pairs rates within each proposal. Both panel comparisons describe these specific histories.

\section*{Reproducibility}
Extract \texttt{audit-software.zip} alongside \texttt{audit-data.zip} to reproduce the reported tables. The software replays the reported comparisons from saved logits and numeric answers. It also includes the MATH generator, adapter fitting and AdamW branch code. Hashed question IDs reconstruct the original prompts from the cited benchmark releases. Appendix~\ref{app:temperature} describes temperature fitting, uncertainty and evaluation splits.

\section*{Use of AI Assistance}\label{sec:p29-ai}
AI tools assisted with software, numerical checks and manuscript editing.

\clearpage
\linespread{1}\selectfont
\begingroup
\emergencystretch=1em
\bibliography{references}
\endgroup

\appendix

\raggedbottom

\noindent\textbf{Formal tools.} Appendices~\ref{app:conformal_margin}--\ref{app:proofs} give the marginal baseline, drift bounds and proofs.

\noindent\textbf{Centered signs and training.} Appendices~\ref{app:freshcenter}--\ref{app:sampling-risk-details} detail the paired reward audits. Appendix~\ref{app:fresh-training} gives the arithmetic extraction and LoRA controls.

\noindent\textbf{Incoming gradients and optimizer state.} Appendices~\ref{app:followup-design}--\ref{app:optimizer-history} give parameter-space, matched-trajectory and independent-history comparisons.

\noindent\textbf{Full steps and finite panels.} Appendices~\ref{app:betting}--\ref{app:readout-screen} give the anytime test, its sensitivities and earlier scheduled-look controls.

\section{Marginal Conformal Baseline and Adaptive Intervals}
\label{app:conformal_margin}
The following marginal baseline controls the probability of a wrong routed sign over all draws. The main audit controls the error rate conditional on admission. Other language-model applications of conformal prediction include factuality, calibration, multiple-choice answering and generation~\citep{quach2024cp,mohri2024factuality,kumar2023conformal_llm,yadkori2024conformal,cherian2024llm}.
Here we audit one scalar reward before centering. Write $R$ for its verified value, $\hat r(X,Y)$ for its estimate and $\tau\ge0$ for the required margin. Unlike the group error in Section~\ref{sec:setup}, this margin event uses strict shortfalls. At $\tau=0$ a verified zero lies on the boundary. We abstain if the interval is exactly $\{0\}$ and both signs would qualify.
Given a calibration set $\cD_{\mathrm{cal}}=\{Z_i=(X_i,Y_i,R_i)\}_{i=1}^{n}$, define residual scores $S_i=|R_i-\hat r(X_i,Y_i)|$. Following split-conformal prediction~\citep{vovk2005algorithmic,angelopoulos2023gentle}, for marginal error level $\alpha\in(0,1)$, set
\begin{equation}
\label{eq:finite_sample_quantile}
    \begin{aligned}
    k_\alpha&=\left\lceil (n+1)(1-\alpha)\right\rceil,\\
    \hat q_\alpha&=
    \begin{cases}
        S_{(k_\alpha)}, & k_\alpha\le n,\\
        +\infty, & k_\alpha=n+1,
    \end{cases}
    \end{aligned}
\end{equation}
where $S_{(1)}\le\cdots\le S_{(n)}$ are the ordered residuals. For a new pair $(x,y)$, the split-conformal interval is
\begin{equation}
\label{eq:interval}
    \cC_\alpha(x,y)=\left[\hat r(x,y)-\hat q_\alpha,\;\hat r(x,y)+\hat q_\alpha\right].
\end{equation}
The gate requires the entire interval to clear the margin. With the tie convention above, its decision is
\begin{equation}
\label{eq:routing}
    b_{\alpha,\tau}(x,y)=
    \begin{cases}
        +1, & \hat r(x,y)-\hat q_\alpha\ge \tau,\\
        -1, & \hat r(x,y)+\hat q_\alpha\le -\tau,\\
        0, & \text{otherwise.}
    \end{cases}
\end{equation}

\begin{definition}[Wrong-sign reward routing]
\label{def:wrong_sign}
For a future example $Z=(X,Y,R)$ and gate $b_{\alpha,\tau}$, define
\begin{equation}
\label{eq:wrong_sign_event}
    \begin{aligned}
    W_{\alpha,\tau}(Z)
    ={}&\{b_{\alpha,\tau}(X,Y)=+1,\; R<\tau\}\\
    &\cup\{b_{\alpha,\tau}(X,Y)=-1,\; R>-\tau\}.
    \end{aligned}
\end{equation}
\end{definition}

\begin{assumption}[Proper splitting and fixed reward estimator]
\label{assump:split}
We condition on a fixed measurable reward estimator. Its training prompts are independent of the calibration and audit samples.
\end{assumption}

\begin{assumption}[Exchangeable calibration distribution]
\label{assump:exchange}
Calibration examples $Z_1,\ldots,Z_n$ and a future example $Z_{n+1}$ are exchangeable conditional on $\hat r$.
\end{assumption}

\begin{theorem}[Split-conformal coverage]
\label{thm:coverage}
Under Assumptions~\ref{assump:split} and~\ref{assump:exchange}, the interval in Eq.~\eqref{eq:interval} satisfies
\[
    \PP\bigl(R_{n+1}\in \cC_\alpha(X_{n+1},Y_{n+1})\bigr)\ge 1-\alpha,
\]
conditional on the fixed estimator $\hat r$. If $S_1,\ldots,S_{n+1}$ are almost surely distinct, then
\[
    \PP\bigl(R_{n+1}\in \cC_\alpha(X_{n+1},Y_{n+1})\bigr)
    \le 1-\alpha+\frac{1}{n+1}.
\]
\end{theorem}

\begin{proposition}[Marginal wrong-sign routing control]
\label{prop:marginal_wrong_sign}
Under Assumptions~\ref{assump:split} and~\ref{assump:exchange},
\[
    \PP\bigl(W_{\alpha,\tau}(Z_{n+1})\bigr)\le \alpha.
\]
Moreover, if $Z_{n+1},\ldots,Z_{n+T}$ are future examples each marginally exchangeable with the calibration set conditional on $\hat r$, then
\[
    \E\left[\sum_{t=1}^{T}\one\{W_{\alpha,\tau}(Z_{n+t})\}\right]\le \alpha T.
\]
\end{proposition}
Because $W_{\alpha,\tau}(Z)\subseteq\{R\notin\cC_\alpha(X,Y)\}$ for every $\tau\ge 0$, we may choose $\tau$ on an independent audit split while retaining the marginal bound.

\paragraph{Group-level centered sign certificate.}\label{sec:group}
Centering gives a negative advantage to a positively scored response whenever its score falls below the group mean. For an active set $A_G$ of completions in group $G$, define centered advantages
\begin{equation}\label{eq:group_adv}
 \begin{aligned}
 A_i^\star&=R_i-\frac{1}{|A_G|}\sum_{j\in A_G}R_j,\\
 \hat A_i&=\hat r_i-\frac{1}{|A_G|}\sum_{j\in A_G}\hat r_j.
 \end{aligned}
\end{equation}
With the active-set rule fixed on an independent split, let $S_G=\max_{i\in A_G}|A_i^\star-\hat A_i|$ and set $S_G=0$ for an empty active set. Let $q_G$ be the split-conformal quantile of the resulting group scores. A group is admitted only if $|A_G|\ge 2$ and every interval $[\hat A_i-q_G,\hat A_i+q_G]$ excludes zero.

\begin{proposition}[Simultaneous group-direction certificate]\label{prop:group}
If calibration groups and a new group are exchangeable conditional on the fixed raw gate and reward estimator, and group-calibration labels were not used to choose that gate, then at group calibration level $\alpha_G$ the probability that any reward-routed completion in the new group has a wrong centered-advantage sign is at most $\alpha_G$.
\end{proposition}
For a fixed group radius, admission is equivalent to requiring $\min_{i\in A_G}|\hat A_i|>q_G$ for a group of at least two. A common radius around an individual reward instead gives a threshold on $|\hat r|$ (Appendix~\ref{sec:adaptive}). Appendix~\ref{app:proofs} proves these coverage statements.

\subsection{Example-adaptive intervals}
\label{sec:adaptive}
The global gate in Eq.~\eqref{eq:routing} depends on magnitude alone. Up to boundary ties, $A_{\alpha,\tau}(x,y)=1$ exactly when $|\hat r(x,y)|\ge\hat q_\alpha+\tau$. An explicit cutoff $c=\hat q_\alpha+\tau$ and a top-$|\hat r|$ gate at the induced fraction yield identical masks when an immutable example ID breaks ties.

Example-dependent widths can change the ranking. Fit a positive scale estimate $\hat s(x,y)$ on reward-model fitting data and floor it consistently as $s(x,y)=\max\{\hat s(x,y),s_{\min}\}$. Studentized calibration uses $S_i^{\mathrm{stu}}=|R_i-\hat r_i|/s_i$ and the quantile rule Eq.~\eqref{eq:finite_sample_quantile}, yielding interval $[\hat r-\hat q_\alpha^{\mathrm{stu}}s,\hat r+\hat q_\alpha^{\mathrm{stu}}s]$. For conformalized quantile regression (CQR), fit lower and upper quantile functions $\hat\ell,\hat u$ on fitting data, calibrate $S_i^{\mathrm{CQR}}=\max\{\hat\ell_i-R_i,R_i-\hat u_i\}$, and route with $[\hat\ell-\hat q_\alpha^{\mathrm{CQR}},\hat u+\hat q_\alpha^{\mathrm{CQR}}]$. Neither scale nor quantile models use calibration, audit, or test labels. For fixed $\tau$ and positive $s$, the studentized gate routes exactly when $(|\hat r|-\tau)/s\ge\hat q^{\mathrm{stu}}_\alpha$. Thresholding this normalized score directly gives the same decisions and sign errors.

\section{Distribution Shift and Recalibration Bounds}
\label{app:drift_theory}
\paragraph{Full-context training.}
We recover the initial and current behavior laws from the saved FP32 letter logits for all six group-gate histories. For a held-fixed question with $K$ choices, let $p,q$ be those categorical laws. The exact total variation of eight independent draws is
\[
 \tfrac12\sum_{c_1+\cdots+c_K=8}\frac{8!}{\prod_j c_j!}
      \left|\prod_j p_j^{c_j}-\prod_j q_j^{c_j}\right|.
\]
An ordered draw vector's probability depends only on its counts. Grouping the terms in the usual TV sum therefore gives the expression above. We average over each 25-opportunity window and take the maximum over windows and seeds separately for each statistic. The initial audit accepts $489/768$ RACE and $335/768$ CommonsenseQA questions. Substituting these empirical fractions and $\beta=.25$ into Equation~\eqref{eq:admission-shift} gives the sample-based diagnostic in Table~\ref{tab:fp32-drift}.

\begin{table*}[t]\centering\small
\setlength{\tabcolsep}{4.3pt}
\begin{adjustbox}{max width=\linewidth}
\begin{tabular}{@{}lrrrrrrr@{}}\toprule
Task & One draw & Exact eight & Coupled eight & Jensen eight & Exact plug-in & Coupled plug-in & Jensen plug-in\\\midrule
RACE & 0.093 & 0.215 & 0.317 & 0.543 & 0.588 & 0.747 & 1.000\\
CommonsenseQA & 0.140 & 0.286 & 0.359 & 0.702 & 0.906 & 1.000 & 1.000\\
\bottomrule\end{tabular}
\end{adjustbox}
\caption{Largest window statistics for the FP32 group-gate trajectories. Coupled eight averages $1-(1-d_i)^8$ over questions and Jensen eight applies it to the mean $d_i$. The plug-in results condition on the archived questions and use sample admission proportions.}
\label{tab:fp32-drift}
\end{table*}

\paragraph{Conditional risk on the logged prompts.}
Keep the selected group gate and teacher bank fixed. On each observed question we sum the eight-draw count probabilities of the admitted groups, and separately of admitted groups with a sign error. For each window the ratio of those two sums gives the exact conditional risk under the empirical distribution of its questions and the chosen answer law. Table~\ref{tab:logged-fp32-risk} averages these window ratios. Observed-policy risk remains much lower than the corresponding total-variation limits. The logged teacher and question distribution enter both calculations, so this comparison is descriptive.

\begin{table*}[t]\centering\small
\setlength{\tabcolsep}{4.3pt}
\begin{adjustbox}{max width=\linewidth}
\begin{tabular}{@{}lrrrrrr@{}}\toprule
Task & Initial admit & Initial risk & Current admit & Current risk & Mean risk change & Largest increase\\\midrule
RACE & 64.62 & 14.84 & 60.67 & 13.59 & -1.25 & +0.01\\
CommonsenseQA & 43.09 & 13.90 & 41.02 & 13.10 & -0.80 & +0.43\\
\bottomrule\end{tabular}
\end{adjustbox}
\caption{Exact integration at the same frozen gate on the 24 observed windows per task. Admissions and conditional risks are percentages. Risk changes are percentage points.}
\label{tab:logged-fp32-risk}
\end{table*}

During multi-step policy training, completion distributions drift away from calibration time, breaking exchangeability~\citep{gibbs2021adaptive,park2020calibrated,barber2023conformal,tibshirani2019conformal}. Section~\ref{sec:training} measures this shift during LoRA training. Across the 25-opportunity windows, the mean single-draw total variation on observed prompts ranged from .011 to .121 (Appendix~\ref{app:fresh-training}). The bounds below concern the joint distribution of an audit unit, which may contain eight draws. On the 1.5B BF16 group-gate trajectories, the maximum window means of single-draw TV are .107632 on RACE and .121083 on CommonsenseQA. The map $F(d)=1-(1-d)^8$ bounds the eight-draw total variation at a fixed prompt by coupling the draws independently. Since $F$ is concave, applying it to the window mean upper bounds the mean of the prompt-specific bounds. The unrounded window means give .598 and .644. Averaging the prompt-specific bounds first gives sharper maxima of .342 and .327, respectively. Paired with the admission fraction for each maximizing seed, these give conditional limits of .796 and .986 in Eq.~\eqref{eq:conditional_drift_bound_beta}. These are plug-in diagnostics on the observed prompts, using initial audit fractions as proxies for admission probabilities.

Let $P_0$ denote the joint distribution of $Z=(X,Y,R)$ at calibration time and $P_t$ the distribution at step $t$. For fixed $\hat r$, let $Q_0$ and $Q_t$ denote the marginal distributions of $S=|R-\hat r(X,Y)|$ under $P_0$ and $P_t$.

\begin{proposition}[Residual-shift degradation of marginal control]
\label{prop:residual_drift}
Let $\hat q_\alpha$ be computed from $n$ i.i.d.\ calibration examples drawn from $P_0$ as in Eq.~\eqref{eq:finite_sample_quantile}. If the future example at step $t$ is drawn from $P_t$ independently of the calibration set conditional on $\hat r$, then
\begin{equation}
\label{eq:residual_drift_bound}
    \PP_{\cD_{\mathrm{cal}}\sim P_0^n,\, Z\sim P_t}\bigl(W_{\alpha,\tau}(Z)\bigr)
    \le
    \alpha + \TV(Q_0,Q_t).
\end{equation}
\end{proposition}

\begin{proposition}[Drift degradation of audited conditional risk]
\label{prop:conditional_drift}
Fix any radius $q$ and let $\rho_0(q)=\PP_{P_0}(A_q(Z)=1)$ and $\eta_0(q)=\PP_{P_0}(W_q(Z)\mid A_q(Z)=1)$. Let $\Delta_t=\TV(P_0,P_t)$. If both laws have positive admission probability, then
\begin{equation}
\label{eq:conditional_drift_bound}
\begin{aligned} &\PP_{P_t}(W_q(Z)\mid A_q(Z)=1)
\\[-.2ex] {}\le{} &
    \min\{1,\eta_0(q)+\Delta_t/\rho_0(q)\}.
\end{aligned}
\end{equation}
If the audit certifies $\eta_0(q)\le\beta$, then
\begin{equation}
\label{eq:conditional_drift_bound_beta}
\begin{aligned} &\PP_{P_t}(W_q(Z)\mid A_q(Z)=1)
\\[-.2ex] {}\le{} &
    \min\{1,\beta+\Delta_t/\rho_0(q)\}.
\end{aligned}
\end{equation}
\end{proposition}

\begin{corollary}[Effect of periodic recalibration]
\label{cor:recalibration}
Recalibration restores the marginal guarantee for samples drawn from the recalibration-time policy distribution, provided fresh calibration samples are independent and exchangeable with subsequent deployment samples. As the policy drifts again, the guarantee degrades according to Eq.~\eqref{eq:residual_drift_bound}.
\end{corollary}

\section{Proofs}
\label{app:proofs}

\begin{proof}[Proof of Theorem~\ref{thm:coverage}]
Conditional on $\hat r$, the residual scores $S_1,\ldots,S_n,S_{n+1}$ are exchangeable. By the split-conformal rank argument with Eq.~\eqref{eq:finite_sample_quantile}, $\PP\{S_{n+1}\le\hat q_\alpha\}\ge 1-\alpha$, which is equivalent to $R_{n+1}\in\cC_\alpha(X_{n+1},Y_{n+1})$. If the scores are almost surely distinct, the rank of $S_{n+1}$ is uniform over $\{1,\ldots,n+1\}$, giving coverage $k_\alpha/(n+1)\le 1-\alpha+1/(n+1)$ for $k_\alpha\le n$ and $1$ otherwise.
\end{proof}

\begin{proof}[Proof of Proposition~\ref{prop:marginal_wrong_sign}]
If $b_{\alpha,\tau}(X,Y)=+1$ and $R<\tau$, then $R<\hat r(X,Y)-\hat q_\alpha$, so $R\notin\cC_\alpha(X,Y)$. Symmetrically, if $b_{\alpha,\tau}(X,Y)=-1$ and $R>-\tau$, then $R>\hat r(X,Y)+\hat q_\alpha$, so $R\notin\cC_\alpha(X,Y)$. Hence $W_{\alpha,\tau}(Z)\subseteq\{R\notin\cC_\alpha(X,Y)\}$, whose probability is at most $\alpha$ by Theorem~\ref{thm:coverage}. Summing expectations gives the $T$-sample bound.
\end{proof}

\begin{proof}[Proof of Theorem~\ref{thm:risk_audit}]
Fix $\lambda\in\Lambda$ independently of the audit sample and write $\eta=\PP_{P_0}(W_\lambda\mid A_\lambda=1)$. Conditional on $a_\lambda=a>0$ admitted observations, $w_\lambda\sim\mathrm{Binomial}(a,\eta)$ because audit examples are i.i.d. The one-sided exact Clopper--Pearson construction gives $\PP\{\eta>U(\lambda)\mid a_\lambda=a\}\le\delta/M$, which holds unconditionally by averaging over $a$ (vacuously at $a=0$ where $U=1$). A union bound over the $M$ candidates yields the simultaneous guarantee with probability at least $1-\delta$, regardless of dependence across candidates on the shared audit set.
\end{proof}

\begin{proof}[Proof of Proposition~\ref{prop:group}]
Conditional on the fixed estimator and raw active-set rule chosen without group-calibration labels, the maxima $S_G=\max_{i\in A_G}|A_i^\star-\hat A_i|$ across calibration groups and a new group are exchangeable. Hence $\PP\{S_{G,\mathrm{new}}>q_G\}\le\alpha_G$. When $S_{G,\mathrm{new}}\le q_G$, every true centered advantage lies inside its estimated interval simultaneously. If every active interval excludes zero, no active completion has an incorrect centered sign. Groups with $|A_G|<2$ abstain and do not enter the error event.
\end{proof}

\begin{proof}[Proof of Proposition~\ref{prop:residual_drift}]
Let $I_q=(q,\infty)$, and write $\E_0$ for expectation over the original calibration sample. For every realized cutoff $\hat q$, the wrong-sign event requires $S>\hat q$. Applying total variation at this fixed cutoff and averaging gives
\[
 \begin{aligned}
 \Pr_t(W_{\alpha,\tau}) &\le \E_0 Q_t(I_{\hat q})\\
 &\le \E_0 Q_0(I_{\hat q})+\TV(Q_0,Q_t)\\
 &\le \alpha+\TV(Q_0,Q_t),
 \end{aligned}
\]
where the last line uses Theorem~\ref{thm:coverage}.
\end{proof}

\begin{proof}[Proof of Proposition~\ref{prop:conditional_drift}]
Write $C_q=\{A_q=1\}\setminus W_q$ for the correct admissions. For $\eta_0(q)+\Delta_t/\rho_0(q)<1$, the new masses of $W_q$ and $C_q$ are at most $\eta_0(q)\rho_0(q)+\Delta_t$ and at least $(1-\eta_0(q))\rho_0(q)-\Delta_t>0$. The conditional error $P_t(W_q)/(P_t(W_q)+P_t(C_q))$ increases in its numerator and decreases in the second mass. Inserting the two bounds gives Eq.~\eqref{eq:conditional_drift_bound}. The other case is bounded by one. Substituting $\eta_0(q)\le\beta$ gives Eq.~\eqref{eq:conditional_drift_bound_beta}. Applying total variation to the admission denominator alone would give the weaker bound $(\beta\rho_0(q)+\Delta_t)/(\rho_0(q)-\Delta_t)$ for $\rho_0(q)>\Delta_t$. The admission probability is a population quantity. Substituting an observed fraction for a certificate requires a lower confidence bound.
\end{proof}

\begin{proof}[Proof of Corollary~\ref{cor:recalibration}]
After recalibration, the fresh calibration set and subsequent samples are exchangeable conditional on $\hat r$ and the recalibrated policy distribution, restoring Theorem~\ref{thm:coverage} and Proposition~\ref{prop:marginal_wrong_sign} until further drift incurs Eq.~\eqref{eq:residual_drift_bound}.
\end{proof}

\section{Matched-Score Centered-Advantage Audit}
\label{app:freshcenter}
For each of SVAMP and ASDiv, we assigned 80/64/64/72 distinct questions to scale fitting, calibration, risk auditing and testing, respectively. We used the same natural SmolLM2-1.7B completions as the reward-readout study. A ridge regression predicted log absolute reward error from four pooled Qwen step scores and the log step count. Of eight completions, we kept the four with the largest magnitude-to-scale ratios. For each retained member, we divided its absolute centered reward by the sum of its scale and the mean scale of the retained group. Both rules thresholded the minimum of these ratios.

The calibrated rule used the $.50,.70,.85,.90$ quantiles of the maximum standardized centered residual. The direct rule used the $.20,.40,.60,.80$ quantiles of the unlabeled group score. We allocated $.05/16$ to each one-sided exact binomial bound across two tasks and eight candidates per task. Each rule selected the qualifying nonempty candidate that admitted the most audit groups.

At fixed test shares of one quarter, one half and three quarters, $16/18,33/36,51/54$ groups on SVAMP and $17/18,35/36,53/54$ on ASDiv had at least one sign error. The corresponding counts for individual signs were $55/72,113/144,177/216$ and $61/72,120/144,174/216$. These shares describe the test sets independently of threshold selection. Neither rule certified any admissions on either task, so we stopped before policy training.

\section{Auditing a Centered-Update Decision at a Fixed Label Budget}
\label{app:decision-group}
We assigned 120 questions per task to fitting, 180 to auditing and 120 to testing, keeping repeated question bodies in the same split. We fitted a response model on the first half of the fitting questions. Groups needed at least two distinct parsed answers. We took up to two responses with the leading answer and up to two remaining responses in draw order. The fitted reward credited the leading class and the oracle credited the gold final number. We centered each reward within the group and counted a group error if any signs differed. The margin rule used the difference between the two highest class scores. The direct predictor used class scores, agreement, dispersion and the number of classes.

In the initial comparison of two scores, the direct predictor qualified on SVAMP with 1 error among 29 audit groups (upper bound 24.4\%). It admitted 16 of 120 test groups. The 1 erroneous group accounted for 4 wrong signs among 61 updates. The centered-margin rule abstained on SVAMP. Both rules abstained on ASDiv.

\begin{table}[htbp]
\centering\small
\setlength{\tabcolsep}{2pt}
\begin{adjustbox}{max width=\linewidth}
\begin{tabular}{llrrr}
\toprule
Task & Rule & Errors & Upper & Held \\
\midrule
ASDiv & Direct reliability & 0/17 & 30.5 & 0 \\
ASDiv & Direct margin & 0/17 & 30.5 & 0 \\
ASDiv & Stratified margin & 1/18 & 38.2 & 0 \\
SVAMP & Direct reliability & 1/29 & 25.6 & 0 \\
SVAMP & Direct margin & 1/28 & 26.4 & 0 \\
SVAMP & Stratified margin & 1/29 & 25.6 & 0 \\
\bottomrule
\end{tabular}
\end{adjustbox}
\caption{Best audit upper bound (\%) across each rule\textquotesingle s four operating points in the expanded 24-cell family (4 thresholds $\times$ 3 rules $\times$ 2 tasks). Held counts the held-out groups deployed after applying the 25\% risk requirement.}\label{tab:decision-group}
\end{table}

The second registration added a rule with separate margin cutoffs according to whether the leading class accounted for at least half of the eight draws. The joint adjustment covered 24 comparisons (Table~\ref{tab:decision-group}). All three rules abstained. None gained admissions over the others, and we stopped before training.

After text normalization, none of the 840 new questions exactly matched any of the earlier 560 questions. With numbers masked, a character 5-gram cosine similarity of $\ge 0.90$ identified 225 pairs involving 146 new questions (143 from SVAMP). All three rules still abstained after we removed these 146 questions and kept the original scores and cutoffs.

\section{Categorical Sampling and Multi-Class Accounting}
\label{app:sampling-risk-details}

\subsection{Protocol and question-level accounting}
\label{sec:category-audit}
\label{app:categorical-endpoints}
On RACE and CommonsenseQA~\citep{lai-etal-2017-race,talmor-etal-2019-commonsenseqa}, Qwen2.5-1.5B drew eight answers per question. We kept all occurrences of the two most frequent distinct classes and excluded unanimous groups. An independently chosen Mistral-7B teacher scored the classes under two rotations of answer positions. The initial samples comprised 1,219 distinct RACE articles and 1,093 CommonsenseQA stems. Of the audit groups, 152/488 and 111/437 were eligible, respectively. Every policy abstained at the 25\% risk limit. For the fresh comparison we assigned 3,000 unseen training sources per task to fitting (20\%), auditing (40\%) and testing (40\%). Model weights remained fixed.

We compared four rankings. Two used the teacher probability over all classes or over the retained pair. The others used a directly audited logistic predictor with nine features, with and without a veto for an outside class. The initial one-sided exact binomial bounds allocated $.05/32$ across two tasks, four rankings, two target admission fractions on the fitting split (40\% and 70\%) and two endpoints. Pairing the native sampler with a 50/50 native--uniform mixture increased the family to 64. Independent test bounds used $.05/16$ initially and $.05/32$ on the fresh panels. The veto failed to improve admissions over direct thresholding by the required 5 points on both tasks, so we stopped before training.

\begin{table*}[t]\centering\small\begin{adjustbox}{max width=\linewidth}
\begin{tabular}{@{}llrrrrrr@{}}\toprule
Domain & Sampling & Eligible & Opposite & Gold zero & Group error & Single error & Gap [adjusted CI]\\\midrule
RACE & Initial native & 159 & 33 & 26 & 37.1 & 29.3 & 7.8 [3.9, 12.5] \\
CommonsenseQA & Initial native & 128 & 28 & 21 & 38.3 & 30.0 & 8.3 [3.7, 13.7] \\
RACE & Fresh native & 346 & 89 & 51 & 40.5 & 32.9 & 7.5 [4.7, 10.6] \\
CommonsenseQA & Fresh native & 369 & 97 & 78 & 47.4 & 37.3 & 10.2 [7.0, 13.5] \\
RACE & Fresh exploratory & 1,168 & 114 & 163 & 23.7 & 17.7 & 6.1 [4.8, 7.4] \\
CommonsenseQA & Fresh exploratory & 1,192 & 133 & 274 & 34.1 & 24.9 & 9.3 [7.9, 10.8] \\
\bottomrule\end{tabular}
\end{adjustbox}\caption{Errors among all eligible held-out groups prior to threshold selection. Group and single errors are percentages; the paired percentage-point gap uses a source bootstrap interval adjusted across the six panels.}\label{tab:category-decomposition}\end{table*}

For every logged list of active actions, we recomputed both gradients. All agreed with Proposition~\ref{prop:directions}.

\begin{table*}[t]\centering\small\maxsizebox{\linewidth}{!}{%
\begin{tabular}{@{}llrrrrrr@{}}\toprule
Panel & Sampling & Test questions & Eligible & Direct admits & Reversed & Spurious & Risk upper (\%)\\\midrule
RACE (initial) & Native & 488 & 159 & 0 & 0 & 0 & --- \\
CommonsenseQA (initial) & Native & 438 & 128 & 0 & 0 & 0 & --- \\
RACE (fresh) & Native & 1,200 & 346 & 0 & 0 & 0 & --- \\
CommonsenseQA (fresh) & Native & 1,200 & 369 & 0 & 0 & 0 & --- \\
RACE (fresh) & Exploratory & 1,200 & 1,168 & 851 & 26 & 48 & 11.9 \\
CommonsenseQA (fresh) & Exploratory & 1,200 & 1,192 & 816 & 42 & 113 & 23.3 \\
\bottomrule\end{tabular}%
}\caption{Held-out test decisions for direct thresholding audited on the centered group endpoint (Qwen2.5-1.5B student, Mistral-7B teacher). Reversed and spurious counts refer to admitted groups; risk upper limits are multiplicity-adjusted one-sided bounds on test groups. A dash denotes zero admissions. Fresh native and exploratory panels share identical prompts.}\label{tab:category-release}
\end{table*}

\paragraph{A second student on the same questions.}
We score the fresh test questions from both tasks with Llama-3.2-3B-Instruct at the first answer-token position. We keep the question IDs, teacher scores, option scoring rule and draw seeds fixed. The checkpoints use Meta's original BF16 weight shards with the pinned public mirror's tokenizer and chat template. The native draws use the same temperature and the exploratory draws add the same uniform component as for Qwen. We resample whole questions and account for the twelve gap comparisons in Table~\ref{tab:llama-mc}.

\begin{table*}[t]\centering\small
\setlength{\tabcolsep}{4.3pt}
\begin{adjustbox}{max width=\linewidth}
\begin{tabular}{@{}lllrrrrrr@{}}\toprule
Task & Sampler & Estimate & Groups & Errors & $R_G$ (\%) & $R_1$ (\%) & Gap (pp) & 95\% interval\\\midrule
RACE & Native & Two retained & 499 & 209 & 41.88 & 31.27 & 10.61 & $[+7.90, +13.49]$\\
RACE & Native & All draws & 499 & 193 & 38.68 & 27.23 & 11.45 & $[+8.49, +14.48]$\\
RACE & Native & $\geq3$ classes & 224 & 90 & 40.18 & 24.78 & 15.40 & $[+11.05, +20.26]$\\
RACE & Exploratory & Two retained & 1179 & 329 & 27.91 & 19.17 & 8.74 & $[+7.12, +10.39]$\\
RACE & Exploratory & All draws & 1179 & 295 & 25.02 & 15.67 & 9.35 & $[+7.80, +11.03]$\\
RACE & Exploratory & $\geq3$ classes & 944 & 243 & 25.74 & 15.15 & 10.59 & $[+8.75, +12.62]$\\
CommonsenseQA & Native & Two retained & 565 & 245 & 43.36 & 33.05 & 10.32 & $[+7.84, +13.03]$\\
CommonsenseQA & Native & All draws & 565 & 235 & 41.59 & 29.67 & 11.92 & $[+9.34, +14.76]$\\
CommonsenseQA & Native & $\geq3$ classes & 246 & 114 & 46.34 & 28.35 & 17.99 & $[+13.57, +22.66]$\\
CommonsenseQA & Exploratory & Two retained & 1193 & 428 & 35.88 & 26.23 & 9.64 & $[+8.10, +11.29]$\\
CommonsenseQA & Exploratory & All draws & 1193 & 384 & 32.19 & 19.40 & 12.78 & $[+10.99, +14.69]$\\
CommonsenseQA & Exploratory & $\geq3$ classes & 1065 & 354 & 33.24 & 19.27 & 13.97 & $[+12.02, +16.07]$\\
\bottomrule\end{tabular}
\end{adjustbox}
\caption{Llama-3.2-3B-Instruct on the same fresh multiple-choice questions as Table~\ref{tab:main-gaps}. Each row gives its own eligible count. The random probe is averaged over the responses retained for that comparison.}
\label{tab:llama-mc}
\end{table*}

\subsection{Transferring one numerical rule across samplers}
\label{app:fixed-group-rule}
The native and exploratory samplers yielded different numbers of eligible fitting groups (177 and 591 on RACE, 190 and 590 on CommonsenseQA). To hold the decision rule fixed, we applied the exploratory model to both samplers on the same 1,200 test sources per task. We kept the feature scaling, logistic coefficients and audit-selected cutoff fixed. We also froze the comparator based on absolute teacher probability (Table~\ref{tab:same-group-policy}).

\begin{table*}[t]\centering\small\begin{adjustbox}{max width=\linewidth}
\begin{tabular}{@{}llrrrrrr@{}}\toprule
 & & \multicolumn{3}{c}{Native sampling} & \multicolumn{3}{c}{Exploratory sampling}\\
Task & Frozen rule & Admitted & Wrong & Upper (\%) & Admitted & Wrong & Upper (\%)\\\midrule
RACE & Direct predictor & 218 & 56 & 33.8 & 851 & 74 & 11.4 \\
RACE & Absolute teacher score & 191 & 51 & 35.5 & 837 & 89 & 13.6 \\
CommonsenseQA & Direct predictor & 230 & 78 & 42.2 & 816 & 155 & 22.7 \\
CommonsenseQA & Absolute teacher score & 94 & 22 & 36.0 & 465 & 50 & 14.8 \\
\bottomrule\end{tabular}
\end{adjustbox}\caption{Transfer of a single fitted rule at its fixed exploratory cutoff. One-sided test upper bounds adjust for these eight comparisons. Exploratory admissions match Table~\ref{tab:category-release}.}\label{tab:same-group-policy}\end{table*}

\subsection{Multi-class derivation and empirical gap}
\label{app:all-classes}
Let $f_j$ denote the frequency of class $j$ in a nonunanimous sample. For a categorical softmax, binary credit to class $i$ gives the following unscaled, centered logit update
\[
g_i=\frac{1}{n}\sum_{r=1}^n(\one\{a_r=i\}-f_i)(e_{a_r}-\pi)=f_i(e_i-f),
\]
because $\sum_r(\one\{a_r=i\}-f_i)=0$. The teacher credits an observed class $w$, so $0<f_w<1$. If $w\ne y$, the teacher's update is positive in coordinate $w$, whereas the verifier's update there is $-f_y f_w\le 0$, even when the gold class is absent. Thus $g_w\ne g_y$. The credits disagree on a uniformly selected response with probability $f_w+f_y$, giving Eq.~\eqref{eq:all-class-discrepancy}.

Table~\ref{tab:full-support} gives the gaps on all six panels. Among groups with $\ge 3$ classes, every simultaneous lower endpoint exceeded 5 percentage points. The two initial panels had only 34 and 37 such groups, below the registered minimum of 40.

\begin{table*}[t]\centering\small\begin{adjustbox}{max width=\linewidth}
\begin{tabular}{llrrrl}\toprule
Domain & Sampler & Eligible & All-class gap (pp) & $\ge3$ classes & Gap for $\ge3$ [adjusted interval]\\\midrule
RACE & Initial & 159 & 8.3 & 37 & 14.9 [6.4, 25.3]\\
CSQA & Initial & 128 & 8.7 & 34 & 21.3 [9.9, 33.5]\\
RACE & Fresh native & 346 & 8.6 & 87 & 18.7 [11.9, 26.3]\\
CSQA & Fresh native & 369 & 10.8 & 82 & 16.9 [10.5, 23.9]\\
RACE & Fresh exploratory & 1,168 & 7.7 & 915 & 8.8 [7.2, 10.4]\\
CSQA & Fresh exploratory & 1,192 & 12.6 & 1,023 & 13.4 [11.5, 15.3]\\
\bottomrule\end{tabular}
\end{adjustbox}\caption{Whole-group discrepancy minus expected single-response reward error over all eight draws before gating. Bootstrap units are questions with identical draws.}\label{tab:full-support}\end{table*}

\section{Paired Audit in Parameter Space}
\label{app:followup-design}
We froze the backbone and input factor of a rank-4 attention output adapter. At initialization we differentiated with respect to every trainable coordinate using eight on-policy draws per prompt. Each task supplied 1,100 independent source groups, including 413 untouched test groups. We counted a reversal when the reward and gold gradients had negative inner product, and a spurious update when only the reward gradient was nonzero. All four gates had the same label budget (Table~\ref{tab:param-space}).

\begin{table}[htbp]\centering\small
\begin{adjustbox}{max width=\linewidth}
\begin{tabular}{lrrrr}
\toprule
Task / rule & Admit & Rev. & Spur. & Upper \\
\midrule
RACE / categorical & 243 & 17 & 6 & 15.1 \\
RACE / direct & 273 & 18 & 5 & 13.5 \\
RACE / gradient & 244 & 18 & 6 & 15.6 \\
RACE / native & 246 & 17 & 6 & 15.0 \\
CSQA / categorical & 80 & 3 & 2 & 16.3 \\
CSQA / direct & 250 & 23 & 25 & 26.2 \\
CSQA / gradient & 83 & 3 & 4 & 19.0 \\
CSQA / native & 188 & 12 & 14 & 21.3 \\
\bottomrule\end{tabular}
\end{adjustbox}
\caption{Parameter-space audit at initialization: test groups admitted, reversed, spurious, and simultaneous one-sided upper bound on the harm percentage (413 test groups per task).}\label{tab:param-space}
\end{table}

On RACE, the difference in admission rates between the gradient gate and the qualifying direct predictor was $(244-273)/413=-7.0$ percentage points. On CommonsenseQA, the direct predictor's upper bound of 26.2\% exceeded the 25\% limit. The corresponding difference was $-25.4$ points against the qualifying native-confidence gate (188 admissions) and $-40.4$ points against the direct predictor before qualification.

\section{Finite Effect of a Centered Update}
\label{app:actual-step}
We froze Qwen2.5-1.5B and trained rank-8 and rank-32 letter readouts for three passes of momentum SGD on 112 verified questions per task. Each readout projected the final hidden state at random and learned an offset per answer, applied to its native letter variants. For each proposal we copied the starting weights and momentum buffer and drew eight choices from $0.75\,\mathrm{softmax}(z/1.5)+0.25/K$. We averaged Mistral-7B binary rewards over two option orders, centered the rewards and differentiated through the sampling mixture. We took one momentum step with learning rate 0.12 and Frobenius displacement cap 0.10. An increase of $>10^{-6}$ nats in mean cross-entropy on an independent 128-question utility panel counted as harm.

We gave each gate access to 96 witness labels. The four scores were teacher confidence, a fitted classifier's prediction, the negative inner product of the witness loss gradient and the actual displacement (witness slope), and exact witness replay. The fitting, certification and test splits contained 192, 384 and 384 distinct groups. They excluded earlier experiments and the RACE banks of a concurrent study. Each gate could admit every eligible proposal or use the 25th, 50th, 75th or 90th percentile of its fitting scores. We used $0.05/(4\times 4\times 5)$ for audit selection and $0.05/16$ for final bounds (Tables~\ref{tab:finite-loss}--\ref{tab:finite-comparators}). The comparator counts give the proposals each rule selects before the risk limit is applied. On CommonsenseQA at the higher rank, every selected proposal was harmful and no rule qualified. Table~\ref{tab:finite-capacity} compares harms when each rule takes its highest-ranked 96 groups out of 384.

\begin{table}[htbp]\centering\footnotesize\setlength{\tabcolsep}{3pt}\begin{adjustbox}{max width=\linewidth}
\begin{tabular}{lrrrl}\toprule Task & Rank & Harm/eligible & Slope & Best eligible \\ \midrule
RACE & 8 & 11/334 & 334 & confidence (334) \\
RACE & 32 & 0/327 & 327 & confidence (327) \\
CSQA & 8 & 3/332 & 332 & confidence (332) \\
CSQA & 32 & 334/334 & 334 & none (0) \\
\bottomrule\end{tabular}
\end{adjustbox}\caption{One-step loss increases ($>10^{-6}$ nats) on test proposals and admitted counts (384 proposed groups per cell including homogeneous draws).}\label{tab:finite-loss}\end{table}

\begin{table}[htbp]\centering\footnotesize\setlength{\tabcolsep}{3pt}\begin{adjustbox}{max width=\linewidth}
\begin{tabular}{llrrr}\toprule Task/rank & Gate & Admit & Harm & Upper (\%) \\ \midrule
RACE/8 & Confidence & 334 & 11 & 6.9 \\
RACE/8 & Direct fit & 334 & 11 & 6.9 \\
RACE/8 & Slope & 334 & 11 & 6.9 \\
RACE/8 & Exact replay & 334 & 11 & 6.9 \\
RACE/32 & Confidence & 327 & 0 & 1.7 \\
RACE/32 & Direct fit & 327 & 0 & 1.7 \\
RACE/32 & Slope & 327 & 0 & 1.7 \\
RACE/32 & Exact replay & 327 & 0 & 1.7 \\
CSQA/8 & Confidence & 332 & 3 & 3.4 \\
CSQA/8 & Direct fit & 332 & 3 & 3.4 \\
CSQA/8 & Slope & 332 & 3 & 3.4 \\
CSQA/8 & Exact replay & 332 & 3 & 3.4 \\
CSQA/32 & Confidence & 334 & 334 & 100.0 \\
CSQA/32 & Direct fit & 334 & 334 & 100.0 \\
CSQA/32 & Slope & 334 & 334 & 100.0 \\
CSQA/32 & Exact replay & 334 & 334 & 100.0 \\
\bottomrule\end{tabular}
\end{adjustbox}\caption{All four finite-step rules under the 25\% harm limit.}\label{tab:finite-comparators}\end{table}

\begin{table}[htbp]\centering\small\setlength{\tabcolsep}{3pt}\begin{adjustbox}{max width=\linewidth}
\begin{tabular}{lrrrr}\toprule Task / rank & Conf. & Fitted & Slope & Replay \\ \midrule
RACE / 8 & 2 & 0 & 6 & 6 \\
RACE / 32 & 0 & 0 & 0 & 0 \\
CSQA / 8 & 0 & 0 & 0 & 0 \\
CSQA / 32 & 96 & 96 & 96 & 96 \\
\bottomrule\end{tabular}
\end{adjustbox}\caption{Harmful finite updates among the top-ranked 96 groups per rule at equal routing capacity.}\label{tab:finite-capacity}\end{table}

\paragraph{Directional replay on the frozen readouts.} Momentum can change the loss even when the incoming gradient is zero. To isolate the gradient in a controlled setting, we replay double-precision momentum SGD on rank-eight and rank-32 readouts over a frozen Qwen2.5-1.5B backbone. The readout replay is a controlled proxy, not full autoregressive parameter updates. The replay reproduces the original one-step losses within $10^{-10}$ nats. We call a loss increase directional when it exceeds $10^{-6}$ nats.

We clone the parameters and stored velocity $v$ before each proposal. The two copies receive $.9v+g$ and $.9v$, respectively. A third comparison resets velocity and applies $g$ alone. For $H=10$ and $25$ we give the first two copies the same stored questions, draws and rewards after step one. Each branch recomputes its gradient at its own parameters. The contrast $d_H$ uses the same 128 held-out questions for both branches and conditions on the stored continuation (Appendix~\ref{app:paired-horizons}).

\begin{table}[t]\centering\small
\setlength{\tabcolsep}{3.2pt}
\begin{adjustbox}{max width=\linewidth}
\begin{tabular}{@{}lrrrrrr@{}}\toprule
& & & & \multicolumn{3}{c}{Matched $d_H$}\\
Task, rank & $n$ & Full & Grad. & 1 & 10 & 25 \\\midrule
RACE, 8 &334&11&93&93&115&123\\
RACE, 32 &327&0&122&124&145&147\\
CSQA, 8 &332&3&160&160&170&174\\
CSQA, 32 &334&334&146&146&158&160\\\bottomrule
\end{tabular}
\end{adjustbox}
\caption{Counts of changes above $10^{-6}$ nats on 128 utility questions. Full and Grad. compare one step with the starting checkpoint, using inherited and reset velocity respectively. The last three columns compare with a clone carrying the same velocity.}\label{tab:optimizer-ablation}
\end{table}

Table~\ref{tab:optimizer-ablation} counts increases exceeding $10^{-6}$ nats. On rank-32 RACE none of the 327 full steps raises loss beyond this threshold. Yet for 124 of them the optimizer achieves a lower loss with zero incoming gradient. On rank-32 CommonsenseQA every full step raises loss, but only 146 of 334 are worse than the step with velocity alone.

Resetting velocity agrees with the matched $H=1$ verdict on 1,325 of 1,327 proposals. Agreement falls to 1,240 at $H=25$. Changing the loss panel can also reverse the verdict. Two of six independent RACE histories switch their majority classification when we substitute a 32-question half for the full 64-question panel (Appendix Table~\ref{tab:history-outcomes}).

\subsection{Matched optimizer trajectories}\label{app:paired-horizons}
For each of the four readouts we recovered the initial matrix and SGD momentum buffer, together with each eligible test proposal's identifier, sampled answers and credited class. Replaying one step on the original 128 utility questions reproduced all 1,327 stored loss changes within $10^{-10}$ nats. From the same stored state, one branch used the proposed group gradient and the other set $g=0$ on the first step. Both retained momentum $.9$, learning rate $.12$ and Frobenius displacement cap $.10$. The optimizer updated the velocity before capping the displacement.

For each task and rank, a fixed hash selected 24 eligible fitting groups for steps 2--25. Both branches used the same groups in the same order, with identical actions and teacher rewards. Each recomputed the score-function gradient at its own current parameters. The later contrasts therefore condition on four fixed continuations, one per readout. We evaluated both branches in double precision on the same utility panel.

\section{Forecasts Across Independent Optimizer Histories}
\label{app:optimizer-history}
\begin{figure}[htbp]\centering
\includegraphics[width=\columnwidth]{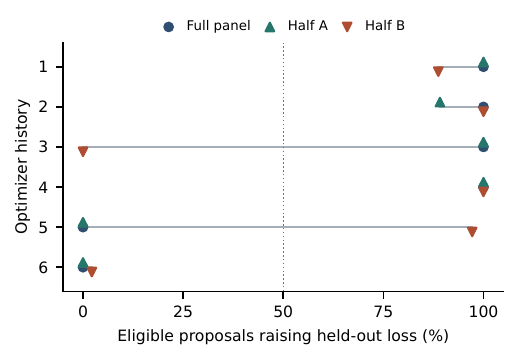}
\caption{Fraction of eligible group steps raising held-out loss ($>10^{-6}$ nats) across six independent RACE optimizer histories. Markers distinguish the full 64-question utility panel from its two disjoint 32-question halves; the dotted line marks the majority boundary.}
\label{fig:history-harm}
\end{figure}

RACE had 16,418 unused articles. CommonsenseQA had only 2,387 of the 3,456 unused questions required, so we ran this comparison on RACE alone. Each of six disjoint histories used 576 distinct articles. We allocated 64 to supervised warm-up, 32 to the witness set, 64 to calibration utility, 64 to test utility, 64 to fitting, 128 to calibration and 160 to final rollouts. Warm-up comprised three epochs with learning rate 0.12, momentum 0.9 and displacement cap 0.10. Before evaluating rollouts, we used the change in witness loss under momentum alone to predict whether a majority of proposals would be harmful. We allocated $0.05/(12\times 5\times 5)$ to each selection bound and $0.05/(12\times 5)$ to each final bound (Table~\ref{tab:history-outcomes}). Figure~\ref{fig:history-harm} shows how the majority decision changes when we evaluate the same proposals on each half of the panel.

\begin{table*}[t]\centering\small\maxsizebox{\linewidth}{!}{%
\begin{tabular}{crlrrrrrr}\toprule
History & Eligible & Forecast & Harmful & $>0.001$ nat & Slope admits & Native admits & Direct admits & Half-panel harms\\\midrule
1 & 133 & harmful & 133 & 120 & 0 & 0 & 0 & 133 / 118\\
2 & 138 & harmful & 138 & 132 & 0 & 0 & 0 & 123 / 138\\
3 & 145 & safe & 145 & 145 & 0 & 0 & 0 & 145 / 0\\
4 & 140 & harmful & 140 & 140 & 140 & 140 & 140 & 140 / 140\\
5 & 142 & harmful & 0 & 0 & 0 & 0 & 0 & 0 / 138\\
6 & 136 & safe & 0 & 0 & 136 & 136 & 136 & 0 / 3\\
\bottomrule\end{tabular}%
}\caption{One bounded update per proposed group across six independent RACE optimizer histories. The final column evaluates the same eligible proposals separately on two disjoint 32-question halves of the utility panel.}\label{tab:history-outcomes}\end{table*}

\section{Free-response and multi-step protocols}\label{app:fresh-training}
\begin{table*}[t]\centering\small
\begin{adjustbox}{max width=\linewidth}
\begin{tabular}{@{}lrrrrrl@{}}\toprule
Prompt & $T$ & Parsed draws / 1,280 & Complete test / 160 & Eligible audit / 256 & Matches & Test wrong/admitted\\\midrule
Calculation & .2 & 1,052 & 86 & 51 & 3 & 4/20\\
Calculation & .9 & 975 & 27 & 32 & abstain & 0 admitted\\
Number only & .2 & 1,273 & 159 & 7 & abstain & 0 admitted\\
Number only & .9 & 1,272 & 157 & 41 & abstain & 0 admitted\\
Step by step & .2 & 668 & 20 & 7 & abstain & 0 admitted\\
Step by step & .9 & 618 & 1 & 1 & abstain & 0 admitted\\
\bottomrule\end{tabular}
\end{adjustbox}
\caption{GSM8K question-level audits. Step by step uses the prespecified extractor. A complete question has a parsed teacher answer and eight parsed student answers. Eligibility additionally requires nonconstant teacher rewards. Calculation uses a retrospective extraction correction. The other formats use fresh panels with extraction fixed before scoring. Each temperature contributes 1,280 test draws. A gate must meet a simultaneous audit upper bound of 25\%.}\label{tab:gsm}
\end{table*}

\paragraph{Original 320-token free-response sampling.}
We sorted the official GSM8K training and test questions separately by hash and took 256 audit and 160 test questions. Qwen2.5-1.5B-Instruct generated eight solutions per question at each of two temperatures, 0.2 and 0.9, with nucleus mass .95 and at most 320 new tokens. A single greedy solution from Qwen2.5-7B-Instruct supplied the teacher's answer at both temperatures. The parser required a unique number on a marked final line, a boxed answer on that line or a line containing only the answer. We treated equivalent decimals and fractions alike. Both scorers gave zero credit to an unparsed student response. An unparsed teacher response excluded the group. We recorded the generation and its parse status for each prompt identifier and reference answer.

The proxy credited agreement with the teacher and the oracle credited agreement with the reference answer. We required both positive and zero proxy rewards in each eligible group. The candidate rules required at least one, three, five or six teacher matches. We allocated one-sided error $.05/8$ to each candidate--temperature pair at audit and $.05/2$ to each selected rule on the independent test split. When admission counts tied, we chose the smaller threshold.

\paragraph{Original arithmetic accounting.} The parser failed on 29/256 teacher answers at audit and 12/160 at test. It missed 842/1,280 student test completions at 0.2 and 815/1,280 at 0.9. At $T=.2$, 95 test groups were eligible and the upper bound on the selected rule's group error was 7.4\%. At $T=.9$ the corresponding figures were 110 and 7.8\%.

A post-hoc parser also accepted a unique number in an explicit concluding sentence or a final displayed answer. This reduced high-temperature test failures to 555/1,280. When we required all eight responses to parse, only 17 and 7 nonconstant audit groups remained eligible at 0.2 and 0.9. The original parser left 2 and 0. We applied the same candidate thresholds separately in each analysis.

\paragraph{Two strict 768-token audits.}
One prompt requested a single line of calculation followed by a marked answer line. The other requested only the number. Both used unconstrained autoregressive generation and the original parser. Each prompt had 256 training questions for audit and 160 independent test questions. The four panels shared no sources with one another or with the original experiment. In a separate paired check, we also used the calculation prompt on the earlier 160 test questions. Extraction rates include every response. The primary sign audit required complete groups with nonconstant rewards. We held the four cutoffs, risk target and simultaneous error allowances fixed across the two prospective comparisons.

On the earlier 160 questions, the parser recovered 972 and 925 of 1,280 responses under the 768-token calculation prompt, compared with 438 and 465 under the shorter instruction. Of the original 842 and 815 failures, 647 and 545 ended before 319 recorded tokens. We changed both the instructions and the token allowance.

On the 160 new calculation questions, the strict parser recovered 74 teacher answers, 38 correct. It yielded 37 and 10 complete test groups at the two temperatures. Neither gate qualified on the 256-question audit split. With the number-only prompt, we recovered all 160 teacher answers and 1,273 and 1,272 student answers. This gave 159 and 157 complete test groups. Only 32 teacher answers and 139 and 106 student answers were correct.

\paragraph{Replaying terminal answer extraction.}
If the strict parser failed, we accepted a single explicit answer marker followed by one numeric literal on the final nonempty line. We excluded ambiguous endings and unmarked calculations. The marker sometimes followed rather than started a calculation line. This rescued 84 of 86 previously unread teacher answers, giving 158 parses and 82 correct answers. At low temperature, the three-match rule made one error in 29 audit admissions (upper bound 22.3\%) and four in 20 independent test admissions (upper bound 43.7\%). On the separate paired-format panel it made two errors in 20 admissions (upper bound 31.7\%). No high-temperature cutoff qualified.

The published GSM8K extractor takes the first number after its literal marker~\citep{cobbe2021gsm8k}. Used alone, it admitted no calculation groups and recovered no number-only test answers. We also kept every strict extraction and applied the published rule to the remaining texts. With this combination the high-temperature three-match rule made three errors in 51 audit admissions (upper bound 19.4\%) and one in 25 independent test admissions (20.4\%). At low temperature it made four errors in 22 test admissions (upper bound 40.3\%). These retrospective comparisons show how extraction alone can change which groups are selected from identical generations.

\paragraph{Independent step-by-step replication.}
We excluded all 1,248 earlier sources and chose 256 new audit and 160 new test questions. We asked for a step-by-step solution ending with a number after the answer marker. The only length restriction was the 1,024-token allowance. Qwen2.5-7B-Instruct produced one greedy answer per question and Qwen2.5-1.5B-Instruct generated eight independent solutions at each temperature with nucleus mass .95. We fixed the corrected terminal-marker parser, thresholds and simultaneous error allowances before scoring.

Of the 612 low-temperature test responses that failed extraction, 271 lacked an answer marker, box or answer cue. Another 248 contained a box but lacked an accepted terminal number. These counts describe the format of the responses and leave the correctness of unparsed answers open. The unit of analysis is the prompt, including all its generations, extractions and the resulting group decision. Among 1,280 test responses per temperature, 493 at .2 and 384 at .9 matched the gold answer. Applying the published marker rule after the primary parser raised the extraction counts to 675 and 646 of 1,280. Only eight and one test groups, respectively, then had complete, nonconstant rewards. Neither temperature yielded a qualifying audit rule.

\paragraph{Boxed answers anywhere in a solution.}\label{app:boxed-answers}
We held the generations fixed for all 416 step-by-step questions. When the prespecified parser failed, we read the last brace-balanced \texttt{\string\boxed} expression anywhere in the response if it contained a number or fraction. At $T=.2$, this recovered 242 of 248 boxed failures and 253 additional test responses in all. The number parsed rose from 668 to 921 of 1,280 and the number of complete test groups from 20 to 58. Among 34 audit groups with complete, nonconstant rewards, we observed two centered-sign errors. The one-match rule qualified (upper bound 23.88\%) and admitted 20/160 test groups, with one error (upper bound 24.87\%).

At $T=.9$, 812/1,280 test responses parsed. Only six audit groups were eligible. Even with zero errors, the upper bound was 57.08\%, so the gate abstained. Requiring agreement among all boxes in a response left the decisions and admitted test questions unchanged. The bounds adjust for thresholds and temperatures within each extraction rule. We chose this replay after inspecting the panels, so the results are retrospective.

\paragraph{A held-out gap with the extractor fixed.}
We draw 16 pilot and 96 test questions from the GSM8K test split, excluding previously used question identifiers. We fix the extractor and sampling protocol before the test. The prompt requests concise reasoning and a single marked answer. We accept the fixed numeric parser's terminal answers or, if that fails, a number or fraction in agreeing complete boxes. We check the parser on synthetic acceptance and rejection cases and report parsing on the disjoint pilot. Qwen2.5-Math-7B-Instruct supplies a greedy answer. Qwen2.5-Math-1.5B-Instruct independently samples eight answers at temperature .9 and nucleus mass .95. Each generation may use up to 512 new tokens. Neither model receives gold answers.

The parser reads 16/16 teacher and 123/128 student pilot responses and yields 14 complete pilot groups. The corresponding test counts are 95/96 and 746/768. The terminal parser alone reads 84/96 and 625/768, respectively. The teacher gives 92/96 correct test answers and the student 651/768. One teacher and 23 student generations reach the cap without ending. None of the three wrong parsed teacher answers enters an eligible group. One has a complete, homogeneous student group. Table~\ref{tab:gsm-generative-gap} uses complete test groups with both a positively and a negatively rewarded response under the teacher. The response check averages over all eight draws of each such group. With zero errors, the one-sided exact 95\% binomial upper limit for group risk also bounds the gap, since $R_1$ is nonnegative.

\begin{table*}[t]\centering\small
\begin{adjustbox}{max width=\linewidth}
\begin{tabular}{@{}lrrrrrrr@{}}\toprule
Group & $n$ & Wrong groups & Wrong probes & $R_G$ (\%) & $R_1$ (\%) & Gap (pp) & 95\% upper limit\\\midrule
All eligible & 20 & 0 & 0 & 0.0 & 0.0 & 0.0 & 13.9\\
Two answers & 13 & 0 & 0 & 0.0 & 0.0 & 0.0 & 20.6\\
Three or more & 7 & 0 & 0 & 0.0 & 0.0 & 0.0 & 34.8\\
\bottomrule\end{tabular}
\end{adjustbox}
\caption{The group--probe gap on free-response GSM8K. Wrong probes count all eight possible probes per group. The estimates condition on the groups that can be scored and have nonconstant teacher rewards. Upper limits for the gap are in points and are pointwise.}\label{tab:gsm-generative-gap}
\end{table*}

\paragraph{Held-out arithmetic with a general teacher.}
We exclude all prior GSM8K panels by question identifier, then reserve 16 parsing canaries and 320 test questions. The marker-or-agreeing-box extractor, prompt, teacher and student checkpoints are fixed before the canaries. Each student produces eight free responses at temperature .9 with top-$p$ .95 and 512 new tokens. The teacher produces one greedy answer. We use Qwen2.5-7B-Instruct as the teacher and repeat with Qwen2.5-Math-1.5B-Instruct and Llama-3.2-3B-Instruct as students. Llama uses Meta's original BF16 weights and the tokenizer and template of the pinned public mirror. Both students use the same teacher completions on the same questions. After an invalid sampling distribution stops the larger-batch Qwen student run, we restart it with eight questions per batch and retain that complete run. The canaries only check the extractor.

For each complete group with nonconstant teacher rewards, we compute $R_G$ from the centered signs and $R_1$ by averaging the eight possible probes. The difference on a group belongs to $\{0,1/8,\ldots,7/8\}$ by Equation~\eqref{eq:all-class-discrepancy}. Let $q$ be the conditional probability of a strictly positive difference. Then its mean is between $q/8$ and $7q/8$. We invert the binomial for positive-gap groups and use the two limits to bound the mean. Allocating $.05/4$ per tail controls the two student intervals together. The bounds describe the sampled protocol and the scoreable groups. Smaller or larger gaps on groups with missing answers are unobserved.

\begin{table*}[t]\centering\small
\setlength{\tabcolsep}{4.3pt}
\begin{adjustbox}{max width=\linewidth}
\begin{tabular}{@{}llrrrrrrrr@{}}\toprule
Student & Classes & Groups & Wrong groups & Wrong probes & Positive gaps & $R_G$ (\%) & $R_1$ (\%) & Gap (pp) & 95\% interval\\\midrule
Qwen2.5-Math-1.5B & All & 14 & 7 & 40 & 4 & 50.00 & 35.71 & 14.29 & $[+0.85, +53.97]$\\
 & Two & 10 & 3 & 24 & 0 & 30.00 & 30.00 & 0.00 & --\\
 & $\geq3$ & 4 & 4 & 16 & 4 & 100.00 & 50.00 & 50.00 & --\\
Llama-3.2-3B & All & 28 & 16 & 82 & 12 & 57.14 & 36.61 & 20.54 & $[+2.80, +57.13]$\\
 & Two & 9 & 4 & 32 & 0 & 44.44 & 44.44 & 0.00 & --\\
 & $\geq3$ & 19 & 12 & 50 & 12 & 63.16 & 32.89 & 30.26 & --\\
\bottomrule\end{tabular}
\end{adjustbox}
\caption{Group and probe errors on free-response GSM8K. Wrong probes sum over all eight probes per eligible prompt. Subsets are descriptive. Simultaneous bounds apply to all eligible groups for each student.}
\label{tab:general-gsm}
\end{table*}

\begin{table*}[t]\centering\small
\setlength{\tabcolsep}{4.3pt}
\begin{adjustbox}{max width=\linewidth}
\begin{tabular}{@{}lrrrrrr@{}}\toprule
Student & Parsed & Correct & Terminal parse & At cap & Complete groups & Eligible groups\\\midrule
Qwen2.5-Math-1.5B & 2,491/2,560 & 2,200/2,560 & 2,045/2,560 & 71 & 282 & 14\\
Llama-3.2-3B & 2,216/2,560 & 1,278/2,560 & 2,216/2,560 & 7 & 129 & 28\\
\bottomrule\end{tabular}
\end{adjustbox}
\caption{Unconditional extraction and group availability. Correct counts parsed gold matches. Complete groups contain a teacher answer and eight parsed student responses.}
\label{tab:general-gsm-parse}
\end{table*}

The concise prompt elicits only the terminal numerical line from the general teacher. Literal-marker and terminal-token checks reproduce the frozen extractor on all teacher answers. The teacher's low score under this wording supplies a setting with more incorrect reward signals. It is a property of this prompted policy.

For the first 32 hash-ordered test questions, we regenerate in singleton batches with the same teacher and prompt. The two batch policies agree on 31 parsed answers and each gets 9/32 correct. All attention masks match the tokenized prompts. Changing to the earlier step-by-step instruction gets 28/32 correct under the frozen extractor. We keep this prompt sensitivity separate from the prespecified concise-prompt comparison.

\begin{table}[t]\centering\small
\setlength{\tabcolsep}{4.3pt}
\begin{adjustbox}{max width=\linewidth}
\begin{tabular}{@{}lrrr@{}}\toprule
Student & Groups & Gap (pp) & 95\% interval\\\midrule
Qwen Math 1.5B & 14 & 14.29 & $[+0.85, +53.97]$\\
Llama 3.2 3B & 28 & 20.54 & $[+2.80, +57.13]$\\
\bottomrule\end{tabular}
\end{adjustbox}
\caption{GSM8K with the same general Qwen 7B teacher. Groups have complete parses and nonconstant teacher rewards. Appendix Table~\ref{tab:general-gsm} gives both error rates and the extraction counts.}
\label{tab:general-gsm-main}
\end{table}

\paragraph{Retrospective change to the teacher prompt.}
We hold all student draws, questions and parsing rules fixed and ask the teacher to solve the problem step by step, show its reasoning, and give its final number after the marker. On the same 320 questions, the step-by-step teacher parses 298 answers and solves 271, compared to 80 correct with the concise prompt. Eligibility depends on which answers the teacher credits. Table~\ref{tab:gsm-prompt-control} reports each student on its new eligible set, and compares both prompts on their shared subset. It reuses the original test questions, motivated by the concise prompt's short answers.

\begin{table*}[t]\centering\small
\setlength{\tabcolsep}{3.5pt}\begin{tabular}{@{}lrrrrrrr@{}}\toprule
Student & Complete & Eligible & Wrong groups & Wrong probes & Positive gaps & Gap (pp) & Joint 95\% interval\\\midrule
Qwen2.5-Math-1.5B & 263 & 54 & 9/54 & 54/432 & 7 & 4.17 & $[+0.58,+23.34]$\\
Llama-3.2-3B & 123 & 80 & 3/80 & 15/640 & 3 & 1.41 & $[+0.07,+10.21]$\\\bottomrule
\end{tabular}
\caption{Step-by-step teacher on the same 320 GSM8K questions. Complete counts groups with eight parsed student draws. Group/probe risks are 16.67/12.50\% for Qwen and 3.75/2.34\% for Llama. On the 13 Qwen and 23 Llama groups eligible under both teacher prompts, the concise and stepwise gaps are 15.38/1.92 and 15.76/4.35 points, respectively.}\label{tab:gsm-prompt-control}
\end{table*}

\subsection{Comparing the two training gates}
\label{app:training-protocol}
\begin{figure}[htbp]
\centering
\includegraphics[width=\linewidth]{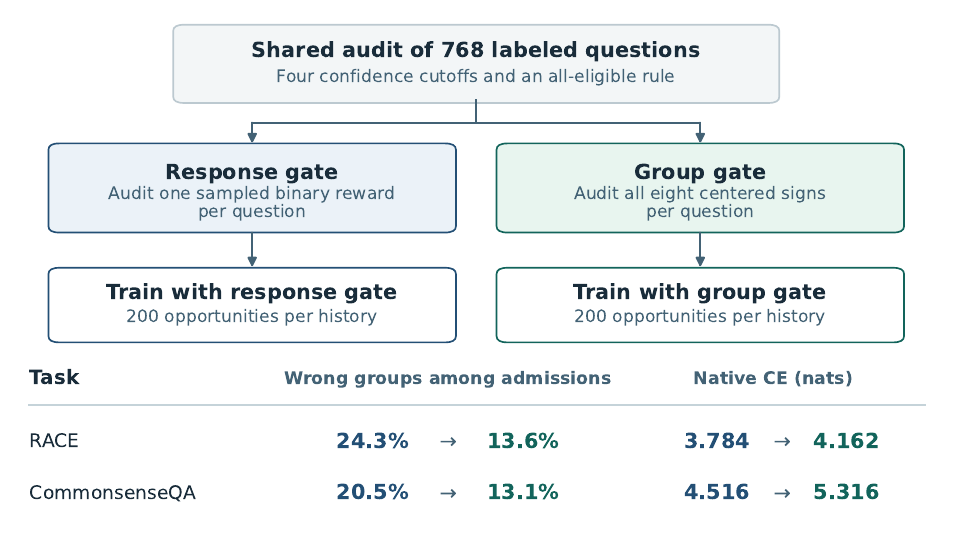}
\caption{Comparing two audits with the same annotation budget. Each rule admits all eligible groups or applies one of four confidence cutoffs. We select one rule for each audit on the same 768 questions. Each selected rule then governs a separate training run. The last two columns show the observed fraction of admitted groups with a sign error and the mean native cross-entropy on held-out questions for the full-context 1.5B runs.}
\label{fig:training-method}
\end{figure}

Figure~\ref{fig:training-method} summarizes the design. We hold the labeled audit questions fixed. Once training begins, each policy samples its own responses, so the two audits need no longer encounter the same groups.

\paragraph{Allocation and policies.}
We sampled one question per RACE high-school article and one normalized CommonsenseQA stem per source. We excluded overly long passages, repeated options and questions on the topical exclusion list. In the original BF16 runs, each tokenizer retained the first 12 and last 372 tokens of prompts longer than 384 tokens. In the teacher bank, 3,476 of 4,256 RACE prompts reached the cap. No CommonsenseQA prompt did. Table~\ref{tab:grpo-original} gives the original results under this truncation rule.

Within each task we assigned disjoint sources to design, audit, seed-specific training, evaluation and stress tests. We found no matches against 10,768 source identifiers from the earlier reward-sign study. Both Qwen sizes used the same CommonsenseQA split. The seeds shared a 256-question evaluation panel for each task. Our paired intervals over questions therefore condition on the fitted seeds.

For $K$ choices we sampled from $\pi(a)=.75\,\operatorname{softmax}(z/1.5)_a+.25/K$. We averaged the Mistral-7B letter logits across two cyclic option orders. The teacher credited the highest-scoring sampled answer. Its confidence was that answer's probability over all choices. Using 256 design prompts, we specified four quantile thresholds and a rule accepting every eligible group. Both gates used the same separate 768 audit labels. One checked a uniformly chosen response, the other all eight centered signs. We assigned one-sided error $.005$ to each of the ten candidate--endpoint pairs. A gate abstained if no candidate qualified. Reusing audit questions across seeds provided no additional independent labels. BF16 scores near a cutoff can vary with GPU and batch shape. Appendix Table~\ref{tab:gate-calibration} reports the ranges over runs.

Each arm saw 800 training sources and 6,400 draws over 200 opportunities. We centered and scaled binary rewards within questions and ran two clipped GRPO epochs per nonempty batch. The clipping parameter was .2 and the coefficient on forward KL to the frozen initial behavior policy was .02. AdamW used learning rate $10^{-4}$, zero weight decay and a unit gradient-norm cap. We set the adapter scale to 16 and dropout to zero. Only the oracle used training labels for updates. We joined these labels separately to monitor all arms retrospectively. We counted labels separately for the audit, the oracle, monitoring and held-out evaluation. Table~\ref{tab:grpo-account} gives the optimizer steps and elapsed time.

On every observed training prompt we recorded the exact change in the categorical sampling law. If the single-draw total variation is $\mathrm{TV}_{1}$, coupling eight independent draws bounds their joint total variation by $1-(1-\mathrm{TV}_{1})^8$. This diagnostic concerns the observed prompts.

\begin{table*}[t]\centering\small
\begin{adjustbox}{max width=\linewidth}
\begin{tabular}{@{}lrr@{\qquad}rr@{\qquad}rr@{}}\toprule
&\multicolumn{2}{c}{1.5B, RACE}&\multicolumn{2}{c}{1.5B, CSQA}&\multicolumn{2}{c}{7B, CSQA}\\
\cmidrule(lr){2-3}\cmidrule(lr){4-5}\cmidrule(lr){6-7}
Training rule & Acc. (\%) & CE & Acc. (\%) & CE & Acc. (\%) & CE\\\midrule
Ungated & 71.48 & 4.531 & 72.14 & 5.709 & 79.95 & 3.782\\
Response gate & 70.18 & 4.771 & 73.18 & 5.547 & 80.99 & 2.934\\
Group gate & 71.35 & 7.156 & 71.88 & 5.583 & 80.99 & 2.934\\
Gold & 71.48 & 5.515 & 75.39 & 5.383 & 85.03 & 2.163\\
\bottomrule\end{tabular}
\end{adjustbox}
\caption{Original BF16 protocol. Held-out answer accuracy and native choice cross-entropy after 200 training opportunities, averaged over three seeds. Within task all policies face the same 256 evaluation questions. The gold arm receives the annotated answer during training.}\label{tab:grpo-original}
\end{table*}

\begin{table*}[t]\centering\small
\begin{adjustbox}{max width=\linewidth}
\begin{tabular}{@{}lrrrrrr@{}}\toprule
 & \multicolumn{3}{c}{RACE} & \multicolumn{3}{c}{CommonsenseQA}\\
\cmidrule(lr){2-4}\cmidrule(l){5-7}
Training rule & Acc.\ (\%) & Native CE & Behavior CE & Acc.\ (\%) & Native CE & Behavior CE\\\midrule
Initialization & 71.48 & 1.328 & 0.795 & 73.05 & 1.441 & 0.829\\
\midrule
Ungated & 73.96 & 3.784 & 0.847 & 72.79 & 3.943 & 0.916\\
Response gate & 73.96 & 3.784 & 0.847 & 73.18 & 4.516 & 0.929\\
Group gate & 72.27 & 4.162 & 0.884 & 71.48 & 5.316 & 0.974\\
Gold & 72.79 & 3.966 & 0.880 & 74.61 & 3.918 & 0.880\\
\bottomrule\end{tabular}
\end{adjustbox}
\caption{Deterministic full-context training on Qwen2.5-1.5B. Greedy accuracy and choice loss at initialization and after 200 opportunities, averaged over three seeds. Losses are nats per answer. Appendix Table~\ref{tab:matched-admissions} holds the number of admitted groups fixed.}\label{tab:grpo}
\end{table*}

\paragraph{Training losses under both protocols.}
\begin{figure}[htbp]\centering
\includegraphics[width=\linewidth]{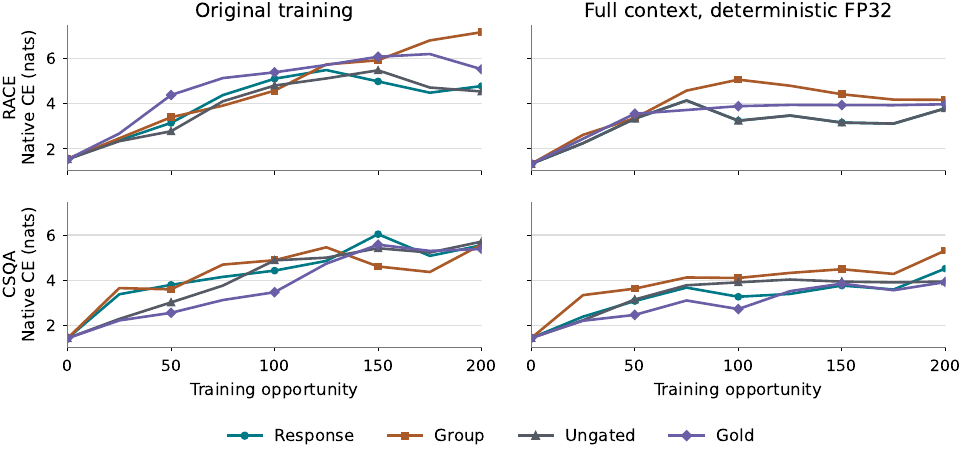}
\caption{Native held-out choice loss during 1.5B training. Each point averages three seeds on the same 256 questions. The original runs use BF16 and a .02 behavior-policy KL weight. The full-context runs use deterministic FP32 and weight .20.}\label{fig:grpo}
\end{figure}
Figure~\ref{fig:grpo} shows the native-CE trajectories. In the original BF16 RACE group arm, the 197 seed--question pairs that stayed incorrect account for 5.272 of the 5.625-nat increase. In the deterministic runs, comparing each final arm with initialization shows rising native and behavior CE even when greedy accuracy improves (Table~\ref{tab:grpo}).

\paragraph{Loss decomposition at the final RACE checkpoint.}\label{app:new-loss-decomp}
We decompose native cross-entropy into the probability of a greedy error and the conditional losses on correct and incorrect questions. Using the ungated arm's conditional losses as the reference, the gold arm's .182-nat increase decomposes into $.170$ from the greater error count, $-.005$ from lower loss among correct answers and $+.017$ from higher loss among incorrect answers. Across errors, the mean norm of the logit vector after subtracting its within-question mean is 16.83 for the gold arm and 15.81 for the ungated arm. The conditioning sets and training updates depend on the arm. The decomposition describes the endpoints without identifying what caused the greater error count.

\begin{table*}[t]\centering\small
\setlength{\tabcolsep}{4.3pt}
\begin{adjustbox}{max width=\linewidth}
\begin{tabular}{@{}llrrrrrr@{}}\toprule
Task & Rule & Initial gap & Final gap & Initial log-part. & Final log-part. & Persistently wrong & CE change\\\midrule
RACE & Ungated & 1.250 & 3.764 & 0.078 & 0.020 & 191 & +9.90\\
RACE & Response & 1.250 & 3.764 & 0.078 & 0.020 & 191 & +9.90\\
RACE & Group & 1.250 & 4.147 & 0.078 & 0.015 & 198 & +10.82\\
RACE & Gold & 1.250 & 3.956 & 0.078 & 0.010 & 197 & +10.20\\
CommonsenseQA & Ungated & 1.376 & 3.925 & 0.065 & 0.019 & 186 & +10.03\\
CommonsenseQA & Response & 1.376 & 4.507 & 0.065 & 0.009 & 180 & +12.27\\
CommonsenseQA & Group & 1.376 & 5.301 & 0.065 & 0.015 & 184 & +14.22\\
CommonsenseQA & Gold & 1.376 & 3.905 & 0.065 & 0.013 & 179 & +10.60\\
\bottomrule\end{tabular}
\end{adjustbox}
\caption{Native cross-entropy decomposition on the full-context runs. The gap is the largest logit minus the gold logit. The last column averages loss changes only over seed--question pairs whose prediction is incorrect at both checkpoints. All loss terms are in nats.}
\label{tab:loss-gap-terms}
\end{table*}

A gold label resolves which answer deserves credit but does not ensure a small worst-case logit gap after updating. This decomposition identifies the term that raises cross-entropy. It does not assign a causal effect to the learning rate, the number of epochs or the exploratory floor.

\paragraph{Full-context and deterministic comparison.}
We rescored RACE in both option orders with complete prompts. Of 4,256 RACE prompts, 3,421 student inputs and 3,460 teacher inputs exceeded 384 tokens. The longest sequences had 730 and 753 tokens, within both 32,768-token windows. Among the 3,460 previously truncated teacher inputs, restoring context changed 428 answers and increased the number correct from 2,495 to 2,590. On the 796 shorter inputs both runs answered 604 correctly. CommonsenseQA already fit both tokenizers' limits (maxima 131 and 111).

We used the same four confidence cutoffs plus the all-eligible policy for the response and group gates. A four-question step supplies two optimizer updates when at least one admitted group has nonconstant training rewards. The 256 evaluation questions are scored at initialization and every 25 opportunities.

The FP32 student used deterministic math attention and a fixed cuBLAS workspace. We disabled TF32 and dropout and weighted the four question gradients in each batch equally. AdamW retained learning rate $10^{-4}$, two clipped epochs and a unit gradient cap. We reselected both gate cutoffs on the same 768 audit labels under each new initial policy. These repeats use the same questions and histories while changing several aspects of the protocol together.

\begin{table*}[t]\centering\small
\begin{adjustbox}{max width=\linewidth}
\begin{tabular}{llrrrr}\toprule
Task & Rule & Admitted / 2,400 & Wrong groups & Wrong (\%) & Mean Adam steps\\\midrule
RACE & Ungated & 1995 & 484 & 24.3 & 400.0\\
CSQA & Ungated & 2027 & 626 & 30.9 & 400.0\\
RACE & Response gate & 1995 & 484 & 24.3 & 400.0\\
CSQA & Response gate & 1441 & 296 & 20.5 & 394.7\\
RACE & Group gate & 1451 & 198 & 13.6 & 392.0\\
CSQA & Group gate & 975 & 128 & 13.1 & 363.3\\
RACE & Gold & 1984 & 0 & 0.0 & 399.3\\
CSQA & Gold & 2038 & 0 & 0.0 & 397.3\\
\bottomrule\end{tabular}
\end{adjustbox}
\caption{On-policy error and training work for the 1.5B full-context runs. Each of the three histories presents 800 questions. Gold uses the verified answer for any group it trains on.}\label{tab:stable-controls}
\end{table*}

On RACE, native loss under the group gate exceeded that under the response gate by $+0.378$ nats (95\% interval $[+0.101,+0.664]$). The difference on CommonsenseQA was $+0.800$ nats (95\% interval $[+0.411,+1.216]$). We resampled paired test questions conditional on the three fitted histories.

\paragraph{Gate selection on identical draws.}\label{app:gate-selection}
We froze the initial full-context student and applied both cutoffs to the same eight draws for each of 2,400 training questions per task. The group gate retained 1,557 of the 2,079 RACE groups admitted by the response gate. On retained questions, the mean initial probability of the top answer was .950 and the mean gold loss was .824 nats. On the remaining 522 these figures were .872 and 1.907. On CommonsenseQA the group gate retained 1,034 of 1,535 groups. Mean top-answer probabilities were .965 and .914 for retained and excluded groups, with losses of 1.052 and 1.818 nats. Retained questions had higher initial confidence and greedy accuracy in every seed and every 50-opportunity window on both tasks. Over the evolving training runs, the group gate reduced admissions by 27.3\% on RACE and 32.3\% on CommonsenseQA. Adam step counts fell by only 2.0\% and 7.9\%, respectively.

For each test question we summed the three paired differences in final correctness (group minus response). For sums from $-3$ through $+3$, the frequencies were $(0,6,14,227,6,2,1)$ on RACE and $(1,6,11,228,7,3,0)$ on CommonsenseQA. The original 10,000 bootstrap draws gave $[-29,+2]/768$ for both tasks. Convolving each empirical distribution 256 times gives the exact bootstrap percentile intervals $[-28,+2]/768$ and $[-29,+2]/768$ in Section~\ref{sec:training}.

\begin{table*}[t]\centering\small
\begin{adjustbox}{max width=\linewidth}
\begin{tabular}{@{}llrrrr@{}}\toprule
Task/model & Target & Passing of 5 & Admits & Errors & Risk upper (\%)\\\midrule
1.5B, RACE & Response gate & 5 & 660 & 128--131 & 23.7--24.1\\
1.5B, RACE & Group gate & 4 & 481--482 & 78--79 & 21.0--21.2\\
1.5B, CSQA & Response gate & 4 & 487--491 & 81--82 & 21.4--21.5\\
1.5B, CSQA & Group gate & 3 & 331--341 & 39--43 & 17.1--17.9\\
7B, CSQA & Response gate & 4 & 475 & 74 & 20.3\\
7B, CSQA & Group gate & 4 & 475 & 87 & 23.3\\
\bottomrule\end{tabular}
\end{adjustbox}
\caption{Original BF16 protocol. Initial-policy gate audit. Minima and maxima across the three seeds are reported where they differ. The 768 independent source labels are common to the two targets. Errors and upper bounds refer to the target actually audited.}\label{tab:gate-calibration}
\end{table*}

\begin{table*}[t]\centering\small
\begin{adjustbox}{max width=\linewidth}
\begin{tabular}{@{}llrrrrrr@{}}\toprule
Task/model & Arm & Admitted & Wrong groups & Wrong (\%) & Adam steps & Train (s) & Eval (s)\\\midrule
1.5B, RACE & Ungated & 2010 & 525 & 26.1 & 400.0 & 107.4 & 50.5\\
1.5B, RACE & Response gate & 2004 & 537 & 26.8 & 400.0 & 107.1 & 50.5\\
1.5B, RACE & Group gate & 1473 & 251 & 17.0 & 392.0 & 105.3 & 50.5\\
1.5B, RACE & Gold & 1991 & 0 & 0.0 & 398.0 & 106.7 & 50.5\\
1.5B, CSQA & Ungated & 2016 & 631 & 31.3 & 400.0 & 37.3 & 7.5\\
1.5B, CSQA & Response gate & 1445 & 301 & 20.8 & 394.7 & 36.7 & 7.5\\
1.5B, CSQA & Group gate & 993 & 136 & 13.7 & 364.0 & 34.4 & 7.6\\
1.5B, CSQA & Gold & 2027 & 0 & 0.0 & 396.7 & 36.2 & 7.5\\
7B, CSQA & Ungated & 2027 & 560 & 27.6 & 400.0 & 38.6 & 14.5\\
7B, CSQA & Response gate & 1475 & 279 & 18.9 & 397.3 & 38.3 & 14.8\\
7B, CSQA & Group gate & 1475 & 279 & 18.9 & 397.3 & 38.2 & 14.9\\
7B, CSQA & Gold & 2023 & 0 & 0.0 & 398.7 & 38.5 & 15.0\\
\bottomrule\end{tabular}
\end{adjustbox}
\caption{Original BF16 protocol. On-policy errors for the rewards actually used, among 2,400 groups offered across the three seeds. Adam steps and synchronized times are per-seed means. Evaluation time covers nine checks on 256 held-out questions. The four arms for a seed run on the same GPU. Frozen-teacher scoring, model loading and checkpoint export are separate setup costs.}\label{tab:grpo-account}
\end{table*}

In the original BF16 runs, the paired 95\% question-bootstrap intervals for accuracy (group minus response) were $[-1.04,+3.52]$, $[-3.52,+0.78]$ and $[+0.00,+0.00]$ percentage points, in model--task order. They condition on the three fitted seeds. The RACE ungated and response rules were identical, yet their sampled action vectors differed on 73/800, 127/800 and 85/800 groups for seeds 11, 29 and 47. The 7B gated trajectories agreed at every evaluation.

The nine student jobs used 3.472 billed GPU-hours including setup, teacher waits, validation and checkpoint storage. Successful teacher scoring used 1,664 additional GPU-seconds. Including 366 billed seconds for recovered teacher attempts brought the combined total to 4.036 GPU-hours. This excludes the GSM8K and stress runs.

In model--task order, the fraction of erroneous admitted groups exceeded .25 in 2/24, 0/24 and 2/24 of the per-seed 25-opportunity windows. Sampling variation alone can take a small window above the nominal limit at fixed population risk.

For 25-opportunity windows with group-gate admissions, we averaged single-draw total variation from the initial behavior policy over prompts. The ranges were 0.013--0.108, 0.046--0.121 and 0.011--0.094 in the same order. In each window we compared group errors and admissions with the initial audit and computed the coupling bound for eight draws (Appendix~\ref{app:drift_theory}).

\subsection{Matching admission volume by random thinning}\label{app:volume-control}
For each 1.5B seed and 50-opportunity window, we take the number of admitted groups in the original full-context group run as a fixed quota. We repeat the response-gated training with the same initialization, questions, order, common random draws, teacher scores and FP32 protocol. Among response-gate admissions under the new policy, we thin groups with a uniform random priority fixed for each question. Retention starts at the ratio of the quota to the original response count and rises if remaining opportunities require a higher rate. When a batch would exceed the quota, the groups with the smallest priorities fill the remaining slots. If a window falls short, we restore its starting state and raise the retention floor on a fixed retry schedule. The quota, retention rule and retries are independent of the held-out outcomes. We match each of the 24 quotas exactly. Table~\ref{tab:matched-admissions} reports training counts, the initial student's accuracy and CE on admitted prompts, and final test quality. Table~\ref{tab:matched-admissions-contrast} compares the arms on the same 256 held-out questions.

\begin{table*}[t]\centering\small
\begin{adjustbox}{max width=\linewidth}
\begin{tabular}{@{}llrrr@{\quad}rr@{\quad}rrr@{}}\toprule
 & & \multicolumn{3}{c}{Training} & \multicolumn{2}{c}{Initial student on admitted} & \multicolumn{3}{c}{Final test}\\
\cmidrule(lr){3-5}\cmidrule(lr){6-7}\cmidrule(l){8-10}
Task & Rule & Admitted & Errors & Steps & Acc. (\%) & Native CE & Acc. (\%) & Native CE & Behavior CE\\\midrule
RACE & Response gate & 1,995 & 484 & 400.0 & 76.9 & 1.088 & 73.96 & 3.784 & 0.847 \\
RACE & Group gate & 1,451 & 198 & 392.0 & 85.1 & 0.775 & 72.27 & 4.162 & 0.884 \\
RACE & Thinned response & 1,451 & 347 & 380.0 & 78.6 & 1.054 & 74.09 & 3.760 & 0.841 \\
CommonsenseQA & Response gate & 1,441 & 296 & 394.7 & 78.6 & 1.295 & 73.18 & 4.516 & 0.929 \\
CommonsenseQA & Group gate & 975 & 128 & 363.3 & 84.3 & 1.006 & 71.48 & 5.316 & 0.974 \\
CommonsenseQA & Thinned response & 975 & 212 & 336.7 & 79.5 & 1.281 & 73.05 & 4.368 & 0.930 \\
\bottomrule\end{tabular}
\end{adjustbox}
\caption{Matched-admission training with three seeds per task. Admissions and sign errors sum over seeds. Steps and test metrics average across seeds. CE is in nats per answer.}\label{tab:matched-admissions}
\end{table*}

\begin{table}[htbp]\centering\small
\begin{adjustbox}{max width=\linewidth}
\begin{tabular}{@{}llrrr@{}}\toprule
Task & Contrast & Accuracy (pp) & Native CE & Behavior CE\\\midrule
RACE & Group $-$ thinned & $-1.82$ [-3.52, -0.26] & $+0.402$ [+0.177, +0.636] & $+0.044$ [+0.012, +0.077]\\
RACE & Thinned $-$ response & $+0.13$ [-1.43, +1.69] & $-0.024$ [-0.196, +0.144] & $-0.007$ [-0.031, +0.017]\\
CommonsenseQA & Group $-$ thinned & $-1.56$ [-3.78, +0.52] & $+0.948$ [+0.529, +1.386] & $+0.044$ [-0.013, +0.103]\\
CommonsenseQA & Thinned $-$ response & $-0.13$ [-1.30, +1.04] & $-0.148$ [-0.339, +0.042] & $+0.001$ [-0.026, +0.030]\\
\bottomrule\end{tabular}
\end{adjustbox}
\caption{Paired differences in test quality at opportunity 200. Pointwise 95\% intervals resample paired questions 20,000 times, holding the three fitted seeds fixed.}\label{tab:matched-admissions-contrast}
\end{table}

\subsection{Question difficulty and learning rate at fixed volume}\label{app:difficulty-factorial}
Within each of 200 original RACE batches, we rank its four questions by gold NLL under the frozen initial student, resolving ties by question identifier. Each intervention uses the two easiest or the two hardest questions. All four arms admit 400 groups and take two AdamW steps per batch. We sample eight answers from the current behavior policy conditional on seeing both a correct and an incorrect answer, and use only verified binary rewards. Thus all arms have zero sign error and every batch has a usable gradient. The conditional sampler draws the count of correct answers from a binomial restricted to counts 1 through 7, then samples incorrect answers from their normalized probabilities and permutes the positions. This isolates the intervention on which questions enter the update at each opportunity. Its results concern the change in question mix under this gold-reward protocol.

We use student seeds 11, 29 and 47, with the same LoRA, behavior floor and KL weight as the main FP32 comparison and learning rates $10^{-4}$ and $2.5\times10^{-5}$. The easy and hard banks have initial accuracies of 98.92\% and 57.17\%, respectively. The training uses two L40S devices and one A10G across seeds, with every contrast within a seed on the same device. We report the same 256 held-out questions for every arm. A temperature fitted by NLL on a separate 256-question design set gives a post-training calibration control for native CE and leaves greedy accuracy intact.

Temperature fitting reduces held-out native CE by 1.10--4.10 nats across the four arms. Lowering the learning rate improves native CE by 1.12 nats in the easy bank and 0.20 in the hard bank. Both low-rate losses still exceed the 1.328-nat initialization loss.

\begin{table*}[t]\centering\small
\setlength{\tabcolsep}{4.3pt}
\begin{adjustbox}{max width=\linewidth}
\begin{tabular}{@{}llrrrrrrrr@{}}\toprule
Bank & Rate & Acc. (\%) & Native CE & Behavior CE & Norm $\checkmark$ & Norm $\times$ & Margin $\checkmark$ & Margin $\times$ & Temp. CE\\\midrule
Initial & -- & 71.48 & 1.328 & 0.795 & 8.11 & 6.14 & 7.39 & -4.38 & --\\
Easy & $10^{-4}$ & 71.48 & 4.895 & 0.906 & 21.42 & 18.98 & 21.67 & -17.12 & 0.793\\
Hard & $10^{-4}$ & 75.26 & 2.015 & 0.762 & 12.91 & 10.64 & 11.97 & -7.98 & 0.675\\
Easy & $2.5\times10^{-5}$ & 72.53 & 3.774 & 0.876 & 17.84 & 15.79 & 17.60 & -13.67 & 0.773\\
Hard & $2.5\times10^{-5}$ & 72.92 & 1.811 & 0.809 & 10.86 & 8.74 & 10.14 & -6.51 & 0.707\\
\bottomrule\end{tabular}
\end{adjustbox}
\caption{Fixed-volume RACE controls. Norm is the centered logit norm. Margin is the gold logit minus the largest foil logit. Marks distinguish correct and incorrect greedy predictions. Temp. CE applies the temperature learned on design questions.}
\label{tab:difficulty-factorial}
\end{table*}

\begin{table}[htbp]\centering\small
\setlength{\tabcolsep}{4.3pt}
\begin{adjustbox}{max width=\linewidth}
\begin{tabular}{@{}lrrr@{}}\toprule
Contrast & Accuracy (pp) & Native CE & Behavior CE\\\midrule
Hard minus easy, original rate & +3.78 $[+1.17, +6.38]$ & -2.879 $[-3.724, -2.093]$ & -0.144 $[-0.204, -0.086]$\\
Hard minus easy, lower rate & +0.39 $[-0.78, +1.56]$ & -1.963 $[-2.545, -1.427]$ & -0.067 $[-0.095, -0.042]$\\
Lower rate, easy bank & +1.04 $[-0.39, +2.73]$ & -1.121 $[-1.545, -0.733]$ & -0.031 $[-0.060, -0.004]$\\
Lower rate, hard bank & -2.34 $[-4.17, -0.65]$ & -0.205 $[-0.407, -0.006]$ & +0.046 $[+0.010, +0.084]$\\
\bottomrule\end{tabular}
\end{adjustbox}
\caption{Paired effects, conditional on the three training seeds. We resample the same 256 questions 20,000 times. Native CE intervals adjust for the four contrasts. Accuracy and behavior CE intervals are pointwise.}
\label{tab:difficulty-factorial-delta}
\end{table}

\section{A sequential test on a finite loss panel}\label{app:betting}
For each proposal, panel A supplies the screening decision. We evaluate all of disjoint panel B to measure how often that decision transfers to other questions. Let $d_i$ be the paired loss change on item $i$ of panel A, with $N$ items and a known bound $|d_i|\le B$. We observe the changes in a uniform random order independent of the losses. If the panel mean $\bar d$ equals $h$, then after $t-1$ observations the next change has conditional mean
\[
 m_t=\frac{Nh-\sum_{i<t}d_i}{N-t+1}.
\]
Under $\bar d\le h$ the conditional mean of $d_t$ is at most $m_t$. For each $c\in\{.05,.15,.30,.50,.75,.90\}$ we start with unit capital. At an interior value $-B<m_t<B$ we multiply that capital by
\[
 1+c\frac{d_t-m_t}{B+m_t}.
\]
To test $\bar d\ge h$ we use $1-c(d_t-m_t)/(B-m_t)$, since the conditional mean is then at least $m_t$. Each factor is nonnegative with conditional expectation at most one under its own null. In each direction the equal-weight mixture of the six capital processes is therefore a nonnegative supermartingale~\citep{waudbysmith2024betting}.

If $m_t=-B$, the null $\bar d\le h$ requires all remaining observations to equal $-B$. We leave its capital unchanged on equality and reject that null on a larger observation. Similarly, when $m_t=B$, the null $\bar d\ge h$ requires every remaining observation to equal $B$. We leave its capital unchanged on equality and reject it on a smaller observation. In each case the other factor is well defined for $B>0$. If $m_t<-B$, the observed sum already implies $\bar d>h$. If $m_t>B$, it implies $\bar d<h$.

We reject a null when its mixture reaches $2/\delta$. Ville's inequality and a union bound give a two-sided error allowance of $\delta=.05$ per proposed step over all looks on panel A. The bound concerns the fixed screening panel and gives no guarantee of agreement with panel B. At the census we use the exact mean and treat ties as safe.

The stress panels share no sources with GRPO training, selection, monitoring or evaluation. Within each task the optimizer states come from separate training histories. We used learning rates $.0001$, $.0005$, $.002$ and $.006$ with the original teacher and with a weakened teacher. On a deterministic half of proposal inputs, the latter cyclically shifted answer scores by a nonzero question-specific offset chosen independently of the gold answer. We fixed the checkpoint, draws, intervention, threshold and rates before measuring any proposed changes. We specified that fewer than four histories with harmful proposals out of six would leave cross-history detection inconclusive. We report all histories and rates. The frequencies describe the interventions studied here.

For native cross-entropy, $B=10^{40}$ nats bounds the paired difference with at most five choices, at most two finite BF16 logits per letter and finite FP32 letter log-sum-exp values. Such a large range makes the two-sided test insensitive to changes of a few nats. We checked finiteness and recomputed losses from stored letter logits in double precision. Under exploratory sampling each choice has probability in $[.25/K,.75+.25/K]$, giving $B=\log(3K+1)$. A prespecified sensitivity analysis clipped native differences to $\pm.25$ nats. Its test concerns the mean clipped difference. We compared clipped and raw verdicts on the full validation panel.

Variants of a batch shared a uniform screening permutation independent of the losses. A miss occurs when the screen accepts a proposal whose validation mean exceeds .01 nats. A safe block occurs when the screen rejects a proposal whose validation mean is at or below .01 nats. One paired evaluation scores the same question before and after an update. Table~\ref{tab:sensitivity} compares the two bounded losses. Table~\ref{tab:bounded-history} gives the decisions separately for each history.

\begin{table*}[t]\centering\small
\begin{adjustbox}{max width=\linewidth}
\begin{tabular}{@{}lrrrrrr@{}}\toprule
Endpoint & Harms & Early & Miss & Safe block & Paired evals & Saving (\%)\\\midrule
Native CE & 231 & 0 & 33 & 26 & 147,456 & 0.0\\
Behavior CE & 164 & 198 & 50 & 48 & 140,042 & 5.0\\
Clipped native difference & 133 & 376 & 10 & 15 & 115,346 & 21.8\\
\bottomrule\end{tabular}
\end{adjustbox}
\caption{Anytime screen at $.01$ nats on 384 proposals. Each row defines harm on its own validation endpoint. The reference cost for two 192-question panels is 147,456 paired evaluations.}\label{tab:sensitivity}
\end{table*}

\paragraph{A native-loss test without an upper-tail assumption.}
Let $b$ denote the mean pre-update loss on all $N=192$ questions in panel A, cached once per optimizer history. If the mean change is at most $h$, the nonnegative post-update losses $L'_i$ sum to at most $N(b+h)$. After $t-1$ observations in random order, the conditional mean of the next loss under this null is at most
\[
 u_t=\frac{N(b+h)-\sum_{i<t}L'_i}{N-t+1}.
\]
For $u_t>0$ and any prespecified $0<c<1$, the factor $1-c+cL'_t/u_t$ is nonnegative and has conditional expectation at most one. We mix the same six capital processes with one-sided error allowance .025. A negative remaining budget rules out the null. At zero remaining budget we leave capital unchanged on a zero loss and reject on any positive loss.

This test can block a proposal early without a variance bound or tail model. Early certification of a small mean would also require control of the unseen upper tail. For every unresolved proposal we use the exact census decision on A.

In the post-hoc replay, 152 of the 202 early blocks followed from the loss budget and 50 from the betting threshold. All six baseline panels were cached. Without this cache we would need 1,152 additional baseline-question evaluations across the six histories.

To study evaluation depth, we sampled 1,000 independent question permutations within each history. At screening depths 24, 48, 96, 144 and 192, the mean numbers of disagreements with full panel B were 110.0, 94.8, 80.0, 69.9 and 59 of 384. Disagreements with full panel A fell to zero at the census. These permutations reuse the six histories.

A replay with only the deterministic budget retains all panel-A verdicts using 68,993 screening evaluations. The combined rule uses 66,932, avoiding 2,061 additional scores. Both policies share the full baseline and validation evaluations. The comparison counts evaluations for cached proposals in their original random order.

\paragraph{A fixed depth at the same evaluation cost.}
For Fixed 174 we average the native loss change over the first 174 items of the original, loss-independent order used in Table~\ref{tab:raw-screen}. Proposals sharing a four-question update batch share the permutation. Relative to full $A$ this rule misses 17 harmful proposals and blocks three safe ones. Relative to $B$ it misses 42 harms and blocks 21 safe proposals. We also draw 1,000 new shared permutations per family of proposals. Mean misses and safe blocks are 10.0 and 5.1 against $A$ and 37.6 and 25.7 against $B$. In this resampling, the central 95\% of total disagreement counts with $B$ runs from 56 to 71. This range reflects the screening order on the same proposals.

\paragraph{Native-screen decisions by history.}
Table~\ref{tab:raw-screen-history} shows the distribution of validation harms, missed harms and safe blocks across histories. The original and perturbed teachers produce 118 and 113 harms out of 192 each. At learning rates $10^{-4}$, $5\times10^{-4}$, .002 and .006 the counts are 54, 49, 60 and 68 out of 96.

\begin{table*}[t]\centering\small
\setlength{\tabcolsep}{4.2pt}
\begin{adjustbox}{max width=\linewidth}
\begin{tabular}{@{}llr@{\quad}rrr@{\quad}rrr@{\quad}rr@{}}\toprule
&&&\multicolumn{3}{c}{One-sided native-CE screen} & \multicolumn{3}{c}{First 48} & \multicolumn{2}{c}{Fixed 174}\\
\cmidrule(lr){4-6}\cmidrule(lr){7-9}\cmidrule(l){10-11}
Task & Seed & Harmful & Recall & Safe blocked & Saving (\%) & Recall & Safe blocked & Saving (\%) & Miss & Block\\\midrule
RACE & 11 & 63/64 & 62/63 (98) & 0/1 (0) & 9.5 & 53/63 (84) & 0/1 (0) & 37.5 & 2 & 0\\
RACE & 29 & 38/64 & 38/38 (100) & 18/26 (69) & 0.9 & 26/38 (68) & 17/26 (65) & 37.5 & 6 & 13\\
RACE & 47 & 40/64 & 23/40 (58) & 4/24 (17) & 4.8 & 24/40 (60) & 10/24 (42) & 37.5 & 17 & 3\\
CSQA & 11 & 63/64 & 59/63 (94) & 1/1 (100) & 9.5 & 58/63 (92) & 1/1 (100) & 37.5 & 4 & 1\\
CSQA & 29 & 7/64 & 1/7 (14) & 1/57 (2) & 0.2 & 0/7 (0) & 5/57 (9) & 37.5 & 6 & 3\\
CSQA & 47 & 20/64 & 15/20 (75) & 2/44 (5) & 2.7 & 14/20 (70) & 1/44 (2) & 37.5 & 7 & 1\\
\bottomrule\end{tabular}
\end{adjustbox}
\caption{Screening 64 proposals per trained history. The one-sided replay reproduced each full-screen verdict. A validation harm raises native cross-entropy by more than .01 nats. Recall and safe blocks show the count, denominator and percent in parentheses. Fixed 174 saves 4.7\% for each history. Savings count separate validation of all 192 questions, with full screening and validation as the reference.}\label{tab:raw-screen-history}
\end{table*}

\paragraph{A zero-gradient control on the same AdamW checkpoint.}
We re-run the 64 RACE seed-11 proposals from the original opportunity-100 adapter and AdamW state, with both moment estimates and the stored step counter of 200. For each proposal the two branches take one AdamW step at the proposal's learning rate, with zero weight decay. The control substitutes an explicit zero tensor on each parameter that receives a gradient in the proposed branch. An inactive batch still produces no step. This comparison keeps the sampled answers, teacher condition and evaluation questions fixed. The initial logits and 48 of 64 proposed-step logit tables reproduce exactly. The maximum absolute change in any proposed logit is 6.75, and all original material-harm decisions reproduce on both panels. The 16 mismatches are confined to 2 proposal batches, with a maximum panel-mean CE difference of 0.068 nats. The paired effects compare branches from the same rerun. A separate calculation reconstructs paired losses directly from the saved logits.

\begin{table*}[t]\centering\small
\begin{adjustbox}{max width=\linewidth}
\begin{tabular}{@{}lrrrrrrr@{}}\toprule
 & \multicolumn{3}{c}{Exceeds .01 nats} & \multicolumn{4}{c}{Full-step versus incoming-gradient decision}\\
\cmidrule(lr){2-4}\cmidrule(l){5-8}
Panel & Full & Zero & Incoming & Both & Full only & Incoming only & Neither\\\midrule
Screening $A$ & 62 & 64 & 26 & 26 & 36 & 0 & 2 \\
Validation $B$ & 63 & 64 & 26 & 26 & 37 & 0 & 1 \\
\bottomrule\end{tabular}
\end{adjustbox}
\caption{Native-CE changes on 64 RACE proposals from one saved AdamW history. Full and Zero compare their respective steps with the current checkpoint. Incoming compares the full step with the zero-gradient step. Each panel has 192 questions.}\label{tab:adamw-clone}
\end{table*}

\begin{figure}[htbp]\centering
\includegraphics[width=.76\linewidth]{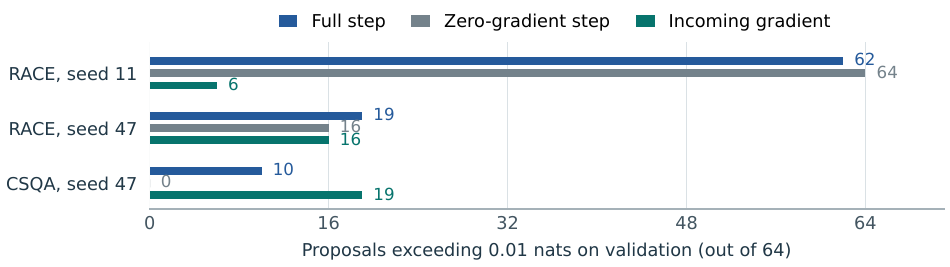}
\caption{Full-step, zero-gradient and incoming-gradient harms in the deterministic FP32 replays. The first two compare their own branch with the starting checkpoint. Incoming gradient compares the full step with the zero-gradient step. All counts use the same 64 proposals per history.}
\label{fig:adamw-replay}
\end{figure}

\paragraph{Deterministic arithmetic across optimizer histories.}
We restart the three archived RACE and CommonsenseQA histories at opportunity 100, with their original adapters and AdamW moments. The recorded questions, truncation, sampled answers, teacher choices, learning rates, and screening and validation panels stay fixed. Both branches compute the forward pass, losses and gradients in FP32 with TF32 disabled. The stored BF16-trained state supplies the starting point. For each history we repeat eight prespecified live proposals, all four zero-gradient controls and the initial scores. Their saved values agree bitwise. We rederive native CE and each threshold decision from the saved logits. Recorded BF16 endpoints and FP32 endpoints have their own initial baselines. The comparison changes arithmetic and execution, including attention kernels and sometimes hardware, so differences record sensitivity to the replay protocol. Figure~\ref{fig:adamw-replay} compares the three validation endpoints.

\begin{table*}[t]\centering\small
\setlength{\tabcolsep}{4.3pt}
\begin{adjustbox}{max width=\linewidth}
\begin{tabular}{@{}llrrrrrrrr@{}}\toprule
History & Panel & Archived full & FP32 full & FP32 zero & FP32 incoming & Both & Full only & Incoming only & Neither\\\midrule
RACE 11 & $A$ & 62 & 62 & 64 & 8 & 8 & 54 & 0 & 2\\
RACE 11 & $B$ & 63 & 62 & 64 & 6 & 6 & 56 & 0 & 2\\
RACE 47 & $A$ & 27 & 28 & 32 & 16 & 14 & 14 & 2 & 34\\
RACE 47 & $B$ & 40 & 19 & 16 & 16 & 13 & 6 & 3 & 42\\
CommonsenseQA 47 & $A$ & 17 & 10 & 0 & 16 & 10 & 0 & 6 & 48\\
CommonsenseQA 47 & $B$ & 20 & 10 & 0 & 19 & 10 & 0 & 9 & 45\\
\bottomrule\end{tabular}
\end{adjustbox}
\caption{Counts per 64 fixed proposals at the .01-nat threshold. Full and Zero compare the respective branch with the checkpoint. Incoming compares the full branch with the matched zero-gradient branch. Both, Full only and Incoming only compare the two FP32 decisions.}
\label{tab:adamw-fp32}
\end{table*}

\begin{table*}[t]\centering\small
\setlength{\tabcolsep}{4.3pt}
\begin{adjustbox}{max width=\linewidth}
\begin{tabular}{@{}llrrrrrr@{}}\toprule
History & Panel & Safe to harm & Harm to safe & Max. change & Mean full & Mean zero & Mean incoming\\\midrule
RACE 11 & $A$ & 2 & 2 & 1.309 & +0.835 & +0.890 & -0.055\\
RACE 11 & $B$ & 1 & 2 & 1.472 & +0.908 & +0.993 & -0.084\\
RACE 47 & $A$ & 1 & 0 & 0.467 & +0.261 & +0.266 & -0.005\\
RACE 47 & $B$ & 0 & 21 & 0.408 & +0.108 & +0.118 & -0.010\\
CommonsenseQA 47 & $A$ & 0 & 7 & 0.579 & +0.094 & -0.204 & +0.298\\
CommonsenseQA 47 & $B$ & 0 & 10 & 0.582 & -0.042 & -0.207 & +0.165\\
\bottomrule\end{tabular}
\end{adjustbox}
\caption{Cross-replay sensitivity and mean branch effects, in nats. The transitions compare archived and FP32 full-step verdicts. Max. change is the largest absolute difference between the protocols in the measured loss change from a full step.}
\label{tab:adamw-fp32-replay}
\end{table*}

For RACE seed 11, the earlier paired BF16 replay marks 26 incoming-gradient harms on $B$, compared with 6 in FP32. Across the two replays the incoming verdict changes on 24/64 proposals on $A$ and 30/64 on $B$. The archived full-step count on $B$ changes only from 63 to 62.

\paragraph{What the frozen answer head bounds.} Both endpoints of each LoRA step share the final RMS normalization, gain $\gamma$ and answer-token rows $w_i$. Before applying the gain, a normalized vector of width $d=1,536$ has norm at most $\sqrt d$ in real arithmetic. Each answer-token logit therefore has magnitude at most $\sqrt d\,\|w_i\odot\gamma\|_2$. Combining the two spellings of each answer by log-sum-exp gave a common loss bound below 270 nats for four and five choices. This real-arithmetic sensitivity analysis gave 39 early stops.

The finite-precision calculation allowed a factor of $2(1+2^{-7})^{d+4}$ and one nat of absolute slack per token row for repeated BF16 rounding in the dot product. The resulting bound was below $8.7\times10^7$ nats and gave zero early stops. A LoRA step changes hidden states throughout the network, so its parameter norm alone gives no comparable logit bound.

Clipping affected 35,739 of 147,456 paired differences and changed 100 verdicts on full panel B. Against the raw validation losses, the clipped screen missed 94 harmful proposals and blocked one safe proposal.

\begin{table*}[t]\centering\footnotesize
\setlength{\tabcolsep}{3.2pt}
\begin{adjustbox}{max width=\linewidth}
\begin{tabular}{@{}llrrrrrrrr@{}}\toprule
&& & \multicolumn{3}{c}{Anytime} &\multicolumn{2}{c}{Full A}&\multicolumn{2}{c}{First 48}\\
\cmidrule(lr){4-6}\cmidrule(lr){7-8}\cmidrule(l){9-10}
Outcome & History & Harm & Miss & Block & Saving (\%) & Miss & Block & Miss & Block\\\midrule
Behavior CE & RACE 11 & 14 & 0 & 18 & 1.6 & 0 & 18 & 6 & 10\\
Behavior CE & RACE 29 & 34 & 6 & 0 & 0.9 & 6 & 0 & 18 & 7\\
Behavior CE & RACE 47 & 32 & 1 & 17 & 8.5 & 1 & 17 & 3 & 11\\
Behavior CE & CSQA 11 & 53 & 20 & 0 & 9.6 & 20 & 0 & 14 & 5\\
Behavior CE & CSQA 29 & 1 & 0 & 8 & 4.8 & 0 & 8 & 0 & 12\\
Behavior CE & CSQA 47 & 30 & 23 & 5 & 4.8 & 23 & 5 & 23 & 10\\
Clipped native CE & RACE 11 & 58 & 4 & 1 & 19.7 & 4 & 1 & 12 & 2\\
Clipped native CE & RACE 29 & 0 & 0 & 0 & 14.2 & 0 & 0 & 0 & 7\\
Clipped native CE & RACE 47 & 7 & 0 & 10 & 13.4 & 0 & 10 & 0 & 22\\
Clipped native CE & CSQA 11 & 60 & 6 & 1 & 21.7 & 6 & 1 & 6 & 2\\
Clipped native CE & CSQA 29 & 0 & 0 & 1 & 31.7 & 0 & 1 & 0 & 4\\
Clipped native CE & CSQA 47 & 8 & 0 & 2 & 29.9 & 0 & 2 & 0 & 1\\
\bottomrule\end{tabular}
\end{adjustbox}
\caption{Decisions by endpoint and trained history on the two bounded sensitivities. Full A and First 48 have fixed per-history costs of 24,576 and 15,360 paired evaluations including validation, respectively. The relative savings for the anytime test use Full A as denominator.}\label{tab:bounded-history}
\end{table*}

\section{Direct Material-Harm Screening Details}
\label{app:readout-screen}

\subsection{Scheduled-look comparison on the earlier readouts}
Let the paired before- and after-step loss differences on screening panel A lie in an interval of width $R$. Write $\bar d_n$ and $s_n^2$ for their sample mean and variance after $n$ articles. At each scheduled look $n_1<\cdots<n_K$ we allocate error $\delta$ and use an empirical-Bernstein interval centered at $\bar d_n$ with half-width
\begin{equation}\label{eq:bernstein}
 h_n(\delta)=\sqrt{\frac{2s_n^2 t}{n}}+\frac{7Rt}{3(n-1)},
\end{equation}
where $t=\log(4/\delta)$ allocates $\delta/2$ to each tail. A one-sided calculation uses $t=\log(2/\delta)$. The \emph{sequential screen} admits a proposal as soon as $[\bar d_n-h_n,\bar d_n+h_n]$ lies wholly below $\eta$ and blocks it if the interval lies wholly above $\eta$. It also blocks any proposal still unresolved at $n_K$. The \emph{fixed screen} examines a single interval at depth $n_K$. For validation we compute one fresh interval for every proposal on disjoint panel B.

\subsection{Finite evaluation depth and source overlap on RACE}
We fitted eight new Qwen2.5-1.5B rank-32 optimizer states on RACE and evaluated 674 eligible updates with displacement cap 0.10. Panels A and B each contained 4,096 articles and shared none. The feature norm and displacement cap bound the width of the paired loss range by $R=2\sqrt{2}(0.100001)$. We used Eq.~\eqref{eq:bernstein} at 32, 128, 512, 2,048 and 4,096 articles with $\delta=0.05/5$ per look.

The registered one-sided calculation ($t=\log(2/\delta)$) placed 480 updates below 0.01 nats at 512 articles and 194 at 2,048, using 643,072 paired evaluations. With the two-sided allocation ($t=\log(4/\delta)$), 179 resolved at 512 and 495 at 2,048, costing 1,105,408 evaluations on A. On panel B all 674 fell below 0.01 nats at $\delta=0.05$. Separate fixed-depth policies at $\delta=0.05$ certified 0/674 at 32 and 128 articles, 511/674 at 512 and 674/674 at 2,048 and 4,096.

\section{Temperature scaling on saved choice logits}\label{app:temperature}
We retain all answer options. For every arm and seed we choose a positive $T\in[0.1,64]$ by minimizing mean multiclass cross-entropy of $z/T$. The 256 test sources per task are hashed into four equally sized folds shared across models and policies. Every prediction uses a temperature learned from the other 192 questions. We compute top-label expected calibration error (ECE) by summing ten fixed confidence bins' absolute accuracy--confidence differences weighted by bin occupancy. We average scores over the three observed seeds. Fold-stratified paired resampling of questions (4,000 replicates) refits each temperature and recomputes the bins. The intervals describe variation across questions conditional on these training fits. Greedy accuracy is invariant for all temperatures in the fit range.

\begin{table*}[t]\centering\small
\begin{tabular}{@{}llrrrrr@{}}\toprule
Task & Arm & Accuracy (\%) & Native CE & Scaled CE & Native ECE (pp) & Scaled ECE (pp)\\\midrule
RACE & Initialization & 71.48 & 1.328 & 0.718 & 22.18 & 6.74\\
RACE & Response & 73.96 & 3.784 & 0.763 & 24.67 & 6.71\\
RACE & Group & 72.27 & 4.162 & 0.791 & 26.95 & 5.77\\
RACE & Thinned response & 74.09 & 3.760 & 0.760 & 24.64 & 5.28\\
RACE & Ungated & 73.96 & 3.784 & 0.763 & 24.67 & 6.71\\
RACE & Gold & 72.79 & 3.966 & 0.761 & 26.96 & 7.12\\
RACE & Easy, original rate & 71.48 & 4.895 & 0.792 & 27.45 & 7.03\\
RACE & Hard, original rate & 75.26 & 2.015 & 0.677 & 21.69 & 5.47\\
RACE & Easy, lower rate & 72.53 & 3.774 & 0.776 & 25.96 & 5.22\\
RACE & Hard, lower rate & 72.92 & 1.811 & 0.709 & 23.12 & 6.80\\
\addlinespace
CSQA & Initialization & 73.05 & 1.441 & 0.735 & 21.66 & 6.48\\
CSQA & Response & 73.18 & 4.516 & 0.829 & 26.20 & 6.62\\
CSQA & Group & 71.48 & 5.316 & 0.862 & 27.32 & 6.79\\
CSQA & Thinned response & 73.05 & 4.368 & 0.818 & 26.14 & 5.77\\
CSQA & Ungated & 72.79 & 3.943 & 0.815 & 25.85 & 6.77\\
CSQA & Gold & 74.61 & 3.918 & 0.773 & 24.46 & 6.44\\
\addlinespace
\bottomrule\end{tabular}
\caption{Qwen2.5-1.5B calibration replay of 42 saved endpoint logs. Each task has 256 distinct held-out questions. The full-precision records include fold assignments, temperatures and scores for each seed.}\label{tab:p29-temperature}
\end{table*}

Relative to initialization, group-gated training increases scaled CE by $.073$ nats on RACE ($[.041,.104]$) and $.127$ on CommonsenseQA ($[.074,.181]$). The RACE hard-minus-easy contrast at $10^{-4}$ is $-.115$ nats after scaling ($[-.156,-.074]$). In that control we can independently learn each temperature on 256 disjoint design questions and evaluate all 256 test questions together. This reproduces the four design-scaled entries in Table~\ref{tab:difficulty-factorial}. The natural gate results above use the common out-of-fold protocol. Table~\ref{tab:p29-temperature} includes the initialization, both natural gates, random thinning and both difficulty-by-rate controls.

\section{Competition-math sign audit}\label{app:math-levels}
We selected problems with a strictly parseable rational boxed reference from six MATH subjects. After exclusions the frame contained 1,476 problems. We drew 16 separate canary questions without replacement, then sampled 320 independent test units with replacement from the remaining frame. A repeated question receives fresh student draws. The Qwen2.5-7B-Instruct teacher used greedy decoding. Qwen2.5-Math-1.5B-Instruct and Llama-3.2-3B-Instruct sampled eight responses at temperature .9 and top-$p=.95$ with a 1,024-token cap. The fixed instruction asks for a step-by-step solution with the final numeric answer after \texttt{\#\#\#\#}. A terminal numeric marker or agreeing numeric boxes supply the answer under the fixed parser. We count all generated answers, including incomplete groups and cap hits, before restricting the sign comparison.

The teacher parsed 251/320 answers. Qwen parsed 2148 of 2,560 draws (398 at cap); Llama parsed 1797 (553 at cap). An eligible group's excess error lies between $1/8$ and $7/8$ when positive and is otherwise zero. We invert exact binomial bounds for the probability of a positive gap and apply those endpoints with a two-family correction. This describes the eligible groups under the prespecified prompt; the rate of eligibility itself differs across students.
\begin{table}[tbp]\centering\small
\setlength{\tabcolsep}{4pt}\begin{tabular}{@{}lrrrrrr@{}}\toprule
&\multicolumn{3}{c}{Qwen}&\multicolumn{3}{c}{Llama}\\
Level&Elig.&Wrong&Probes&Elig.&Wrong&Probes\\\midrule
3 & 17 & 3 & 12 & 19 & 0 & 0\\
4 & 16 & 4 & 27 & 19 & 3 & 6\\
5 & 24 & 8 & 39 & 15 & 2 & 6\\
\bottomrule\end{tabular}
\caption{Descriptive counts by level. Wrong counts groups with a sign error; Probes counts wrong raw rewards among eight per eligible group.}\label{tab:p29-math-levels}
\end{table}

\begin{table}[tbp]\centering\small
\begin{tabular}{@{}llrrr@{}}\toprule
Student & Answers & Eligible & Positive gaps & Gap (pp)\\\midrule
Qwen & Two & 26 & 1 & 0.48\\
Qwen & $\geq3$ & 31 & 12 & 16.53\\
Llama & Two & 16 & 0 & 0.00\\
Llama & $\geq3$ & 37 & 5 & 9.46\\
\bottomrule\end{tabular}
\caption{Descriptive split of eligible MATH groups by the number of distinct parsed student answers. Positive gaps count groups with larger centered-sign error than expected probe error.}\label{tab:math-class-count}
\end{table}

\section{Question-matched end-to-end training}\label{app:two-family-fit}
We use the same splits, Mistral teacher, reward convention, rank-eight query/value LoRA, four-question opportunities, learning rate and KL weight for both families. Llama uses the pinned native chat template. In naturally gated arms each of the 800 opportunities at the question level retains its usual admission draw. In the two fixed-question controls we enumerate the possible count vectors for eight categorical draws, restrict them to accepted vectors and normalize their multinomial masses. We sample one vector and uniformly permute its members, using common sampling uniforms in paired arms. Gold is used for gate calibration and retrospective scoring. The public ledger records all realized admissions and optimizer-step counts. The risk limit remains .25 even when no candidate rule qualifies.
\begin{table*}[tbp]\centering\small
\setlength{\tabcolsep}{4pt}\begin{tabular}{@{}lllrrrrrrr@{}}\toprule
Student&Task&Arm&Acc. (\%)&Raw CE&Scaled CE&Raw ECE&Scaled ECE&Admitted&Steps\\\midrule
Llama & CSQA & Group & 68.23 & 6.144 & 1.027 & 31.64 & 9.32 & 955 & 1056\\
Llama & CSQA & Initial & 67.58 & 1.781 & 0.925 & 23.62 & 5.22 & -- & --\\
Llama & CSQA & Matched group & 69.66 & 4.858 & 0.918 & 29.55 & 8.64 & 955 & 1056\\
Llama & CSQA & Matched response & 69.66 & 4.858 & 0.918 & 29.55 & 8.64 & 955 & 1056\\
Llama & CSQA & Response & 67.84 & 4.982 & 0.956 & 30.99 & 8.91 & 1413 & 1172\\
Llama & RACE & Group & 70.18 & 4.630 & 0.840 & 28.70 & 7.60 & 1450 & 1174\\
Llama & RACE & Initial & 64.45 & 1.714 & 0.866 & 26.32 & 8.27 & -- & --\\
Llama & RACE & Matched group & 71.22 & 4.101 & 0.804 & 27.96 & 8.03 & 1450 & 1174\\
Llama & RACE & Matched response & 72.66 & 4.889 & 0.821 & 26.59 & 6.82 & 1450 & 1174\\
Llama & RACE & Response & 71.35 & 4.259 & 0.814 & 27.32 & 6.63 & 1963 & 1200\\
Qwen & CSQA & Group & 71.48 & 5.316 & 0.860 & 27.32 & 6.24 & 975 & 1090\\
Qwen & CSQA & Initial & 73.05 & 1.441 & 0.733 & 21.66 & 7.20 & -- & --\\
Qwen & CSQA & Matched group & 72.53 & 4.192 & 0.820 & 26.45 & 7.61 & 975 & 1090\\
Qwen & CSQA & Matched response & 72.53 & 4.192 & 0.820 & 26.45 & 7.61 & 975 & 1090\\
Qwen & CSQA & Response & 73.18 & 4.516 & 0.825 & 26.20 & 5.94 & 1441 & 1184\\
Qwen & RACE & Group & 72.27 & 4.162 & 0.790 & 26.95 & 5.51 & 1451 & 1176\\
Qwen & RACE & Initial & 71.48 & 1.328 & 0.716 & 22.18 & 7.14 & -- & --\\
Qwen & RACE & Matched group & 72.01 & 4.170 & 0.779 & 26.93 & 7.70 & 1451 & 1176\\
Qwen & RACE & Matched response & 72.27 & 4.805 & 0.798 & 26.68 & 5.66 & 1451 & 1176\\
Qwen & RACE & Response & 73.96 & 3.784 & 0.760 & 24.67 & 6.35 & 1995 & 1200\\
\bottomrule\end{tabular}
\caption{Scores averaged over seeds 11, 29 and 47. Counts are totals over those seeds. ECE is in percentage points. Temperatures use the independent design questions, so the estimates can differ from four-fold predictions in Table~\ref{tab:p29-temperature}.}\label{tab:p29-family-detail}
\end{table*}

\begin{table*}[tbp]\centering\small
\begin{tabular}{@{}llrrrr@{}}\toprule
Student & Task & Seed & Different supports / selected & Natural corrected/broken & Matched corrected/broken\\\midrule
Llama & CSQA & 11 & 0/313 & 13/18 & 0/0\\
Llama & CSQA & 29 & 0/336 & 13/10 & 0/0\\
Llama & CSQA & 47 & 0/306 & 15/10 & 0/0\\
Llama & RACE & 11 & 500/500 & 10/14 & 6/9\\
Llama & RACE & 29 & 476/476 & 11/11 & 7/9\\
Llama & RACE & 47 & 474/474 & 10/15 & 7/13\\
Qwen & CSQA & 11 & 0/329 & 5/10 & 0/0\\
Qwen & CSQA & 29 & 0/331 & 5/9 & 0/0\\
Qwen & CSQA & 47 & 0/315 & 6/10 & 0/0\\
Qwen & RACE & 11 & 491/491 & 5/7 & 5/5\\
Qwen & RACE & 29 & 494/494 & 4/8 & 4/3\\
Qwen & RACE & 47 & 466/466 & 5/12 & 5/8\\
\bottomrule\end{tabular}
\caption{Training instances on which the two gates permit different teacher-credited answers, and paired held-out predictions. A correction changes a response-gate error to a group-gate success. Broken counts the reverse. Each held-out comparison uses 256 questions.}\label{tab:p29-control-transitions}
\end{table*}

\subsection{Stability and Drift}

The original BF16 RACE ungated and response rules were identical yet differed by 1.30 accuracy points across runs; under FP32 they agree at every checkpoint, and a seed-11 repeat reproduces the draws, logits, adapters and optimizer states. The protocol restores full context and changes the KL weight from .02 to .20; rescoring the 3,460 previously truncated RACE teacher prompts raises correct decisions from 2,495 to 2,590 (Appendix~\ref{app:fresh-training}).

The behavior mixture floors each answer probability at $.25/K$, capping its CE at $\log(4K)$. The mean gold-to-best logit gap grows by 2.51--3.92 nats across the eight task--arm comparisons, while the log-partition term falls. Among group-gated answers wrong at both checkpoints, native loss rises by 10.82 nats on RACE and 14.22 on CommonsenseQA, bounded by the behavior floor. On RACE, nine additional mistakes account for .170 of the .182-nat gold-minus-ungated gap (Appendix~\ref{app:new-loss-decomp}).

For the full-context FP32 group gates, the largest mean one-draw TV is 0.093 on RACE and 0.140 on CommonsenseQA. The exact eight-draw TV reaches 0.215 and 0.286. Substituting the audit admission fractions into Equation~\eqref{eq:admission-shift} gives limits of 0.588 and 0.906 on observed prompts, far above the initial .25 target, while the directly computed risks average 13.59\% on RACE and 13.10\% on CommonsenseQA under the updated laws versus 14.84\% and 13.90\% initially (Appendix~\ref{app:drift_theory}).

Cleaner signs therefore leave two problems for loss auditing: the stricter gate changes which questions supply gradients, and the initial-policy certificate weakens as the policy moves. A direct loss comparison must also account for the optimizer state inherited from earlier updates.

\section{Linked FP32 proposal records}\label{app:linked-fp32}
The 32 proposal questions per task come from a fitting pool excluded from response-gate training and both loss panels. We apply the stored gate to four groups of eight sampled options per proposal. A single wrong nonzero centered sign sets the sign flag for an active proposal. Each of the 192 RACE screening and 384 validation questions belongs to a distinct article in official validation or test; CommonsenseQA uses distinct official validation stems. Both families and all seeds use the same two panels within each task. A full census reads every question on the indicated panel. Differences exceeding $.01$ nats set the loss flags. The code verifies the identity $L_{\rm full}-L_{\rm pre}=(L_{\rm full}-L_{\rm zero})+(L_{\rm zero}-L_{\rm pre})$ item by item.

Each proposal reuses the stored AdamW first and second moments and counter. Training and replay use FP32 with TF32 disabled. All 12 terminal histories come from deterministic FP32 training. We hold draws and admitted groups fixed across the two tested rates. There are 96 distinct opportunities, each used once per rate. The two rates are paired settings. Counts are a census of these specified opportunities; repeated sources and related histories preclude treating 192 as independent draws. The case-selection key was fixed before scoring: among active training-rate proposals with mixed flags on $B$, choose the first by a prespecified hash of family, task, seed and batch index. Every joint pattern is shown below.\par
The three additional experiments used 8.52 billable GPU-hours across 27 completed one-GPU workers: 0.71 for the competition-math generation, 3.88 for the choice fits and endpoint replay, and 3.93 for the optimizer branches. These totals exclude earlier experiments and CPU verification.

\begin{table*}[t]\centering\small
\begin{tabular}{@{}llrrrrrrrrr@{}}\toprule
Student & Rate & No step & 000 & 001 & 010 & 011 & 100 & 101 & 110 & 111\\\midrule
Qwen & $10^{-4}$ & 3 & 13 & 11 & 0 & 1 & 9 & 9 & 0 & 2\\
Llama & $10^{-4}$ & 0 & 19 & 0 & 0 & 2 & 23 & 0 & 2 & 2\\
Qwen & $.002$ & 3 & 1 & 20 & 0 & 4 & 3 & 9 & 0 & 8\\
Llama & $.002$ & 0 & 13 & 0 & 6 & 2 & 17 & 0 & 4 & 6\\
\bottomrule\end{tabular}
\caption{Twelve terminal histories. Columns index sign error, incoming-gradient harm, and full-step harm on $B$, in that order. Per-opportunity records also contain full and zero-branch losses on both panels.}\label{tab:p29-linked-patterns}
\end{table*}

\end{document}